\documentclass[10pt,letterpaper]{article}

\usepackage[letterpaper,left=1.2in,right=1.2in,top=1in,bottom=1in,footskip=0.45in]{geometry}
\usepackage{iftex}
\ifPDFTeX
  \usepackage[T1]{fontenc}
  \usepackage[helvratio=0.9]{newtxtext}
\else
  \usepackage[helvratio=0.9]{newtxtext}
\fi
\usepackage{newtxmath}
\usepackage{amsmath}
\usepackage{graphicx}
\usepackage{booktabs}
\usepackage[table]{xcolor}
\usepackage{float}
\usepackage{array}
\usepackage{enumitem}
\usepackage{caption}
\usepackage{microtype}
\usepackage{titlesec}
\usepackage{fancyhdr}
\usepackage[skins]{tcolorbox}
\usepackage{tikz}
\usepackage[numbers,sort&compress,square]{natbib}
\usepackage[colorlinks=true,linkcolor=ohblue,citecolor=ohblue,urlcolor=ohblue]{hyperref}
\usepackage[capitalise,noabbrev,nameinlink]{cleveref}

\definecolor{ohink}{HTML}{1D1D1B}
\definecolor{ohmuted}{HTML}{6B6A66}
\definecolor{ohcap}{HTML}{55544F}
\definecolor{ohrule}{HTML}{BDBCB6}
\definecolor{ohpanel}{HTML}{FAFAF7}
\definecolor{ohpanelrule}{HTML}{E3E2DD}
\definecolor{ohgroup}{HTML}{F1F0EC}
\definecolor{ohblue}{HTML}{1F5FAD}
\definecolor{ohbluefill}{HTML}{EEF4FC}
\definecolor{ohteal}{HTML}{0F766E}

\titleformat{\section}{\sffamily\bfseries\large\color{ohink}}{\thesection}{0.75em}{}
\titleformat{\subsection}{\sffamily\bfseries\normalsize\color{ohink}}{\thesubsection}{0.75em}{}
\titleformat{\paragraph}[runin]{\normalfont\bfseries}{}{0pt}{}
\titlespacing*{\section}{0pt}{16pt plus 3pt minus 2pt}{7pt}
\titlespacing*{\subsection}{0pt}{11pt plus 2pt minus 2pt}{5pt}
\titlespacing*{\paragraph}{0pt}{5pt plus 1pt minus 1pt}{0.7em}
\setlist{itemsep=2pt,topsep=3pt,parsep=0pt,leftmargin=2.2em}

\arrayrulecolor{ohrule}
\fancypagestyle{firstpage}{%
  \fancyhf{}%
  \fancyfoot[L]{\sffamily\footnotesize{\color{ohteal}\rule{5pt}{5pt}}\hspace{5pt}{\color{ohmuted}An Openhagen technical report}}%
  \fancyfoot[R]{\small\color{ohmuted}\thepage}}

\newcolumntype{L}[1]{>{\raggedright\arraybackslash}p{#1}}

\newcommand{\capt}[1]{\textbf{\color{ohink}#1}}

\newcommand{\ohmark}{%
  \begin{tikzpicture}[baseline=-0.6ex]
    \fill[ohteal] (0,0) circle (0.36cm);
    \begin{scope}[shift={(-0.21cm,-0.16cm)},x=0.013125cm,y=0.013125cm]
      \fill[white] (0,16) arc[start angle=180,end angle=360,radius=16] -- (24,16)
                   arc[start angle=0,end angle=-180,radius=8] -- cycle;
      \fill[white] (8,16) -- (24,16) -- (16,24) -- (9.333,24) .. controls (8.597,24) and (8,23.403) .. (8,22.667) -- cycle;
    \end{scope}
  \end{tikzpicture}}

\hypersetup{pdftitle={Delivered Sooner: Learned Brevity Travels With a Reasoning Model's Feed-Forward Weights},pdfauthor={Alexander Boesgaard Lorup}}

\begin{document}
\thispagestyle{firstpage}

\begin{tcolorbox}[enhanced,colback=ohpanel,colframe=ohpanelrule,boxrule=0.5pt,arc=7pt,left=16pt,right=16pt,top=16pt,bottom=12pt]
{\sffamily\bfseries\fontsize{17}{21.5}\selectfont\color{ohink}\raggedright\hyphenpenalty=10000\exhyphenpenalty=10000 Delivered Sooner: Learned Brevity Travels With a Reasoning Model's Feed-Forward Weights\par}
\vspace{4pt}
{\sffamily\normalsize\color{ohmuted}Two-way weight transplants between Qwen3.5-9B and Concise-9B\par}
\vspace{9pt}
{\sffamily\bfseries\small\color{ohink}Alexander Boesgaard Lorup\par}
\vspace{2pt}
{\sffamily\small\color{ohmuted}Openhagen\par}
\vspace{11pt}
{\small
We trained Concise-9B from Qwen3.5-9B to stop thinking once its answer is fixed. Because we hold both checkpoints, we can move trained weights between them in both directions. The feed-forward (MLP) update carries the learned brevity both ways: copied into the parent, it recovers 83\% of Concise-9B's token saving, and restored to the parent's values inside Concise-9B, it undoes 77\% (89\% and 70\% on newly written problems). At matched size, MLP changes shorten reasoning more than attention changes, and the down projections carry the largest single share. The update changes when answers are delivered, not whether they are available: by 8,192 tokens a correct answer was available, in a forced readout or the final response, almost equally often for the parent and the transplant (367 and 366 of 512 questions), yet the transplant delivered 232 correct answers against 144, and from identical partial traces it delivers correct repairs sooner (56 against 30 of 192). What falls is reconsideration language such as \emph{Wait}, while explicit verification keeps its rate; the update is not a stop switch. On a registered 768-question test the transplant used 24\% fewer tokens with final accuracy $+1.69$ points [$-0.52$, $+3.91$]; on newly written problems it was 1.6 points lower [$-3.9$, $+0.8$], so preservation there is not established. In a second lineage, trained by reinforcement learning, the MLPs carry both the brevity and that model's accuracy cost, in both directions. The change is broad and depends on the model that receives it.\par}
\vspace{9pt}
{\small\textbf{Date:} {\color{ohmuted}December 2026}\hfill\raisebox{-0.5ex}{\ohmark}\par}
\end{tcolorbox}
\vspace{4pt}

\section{Introduction}\label{sec:intro}
Reasoning models often keep thinking after they already have the answer \citep{chen24overthinking}, and that extra thinking is paid for in tokens and latency \citep{sui25stop}. Training can remove much of it. Concise self-training turned Qwen3.5-9B into Concise-9B, which generated 0.66 times as many tokens as its parent on 8,983 held-out problems \citep{lorup26}. Its estimated accuracy difference was $-0.20$ percentage points \citep{lorup26}.

What such training removes, and where it puts the change, is not known. A model that thinks less could have learned to find its answer sooner, or to stop deliberating once the answer is found. The change could be spread across the network, or carried by one kind of weight. We can answer both questions here because we trained the model ourselves. We hold the parent and the trained child, so we can copy trained weights into the parent and restore parent weights inside the child, with questions, seeds and serving held fixed.

\begin{figure}[p]
\centering\includegraphics[width=0.93\linewidth]{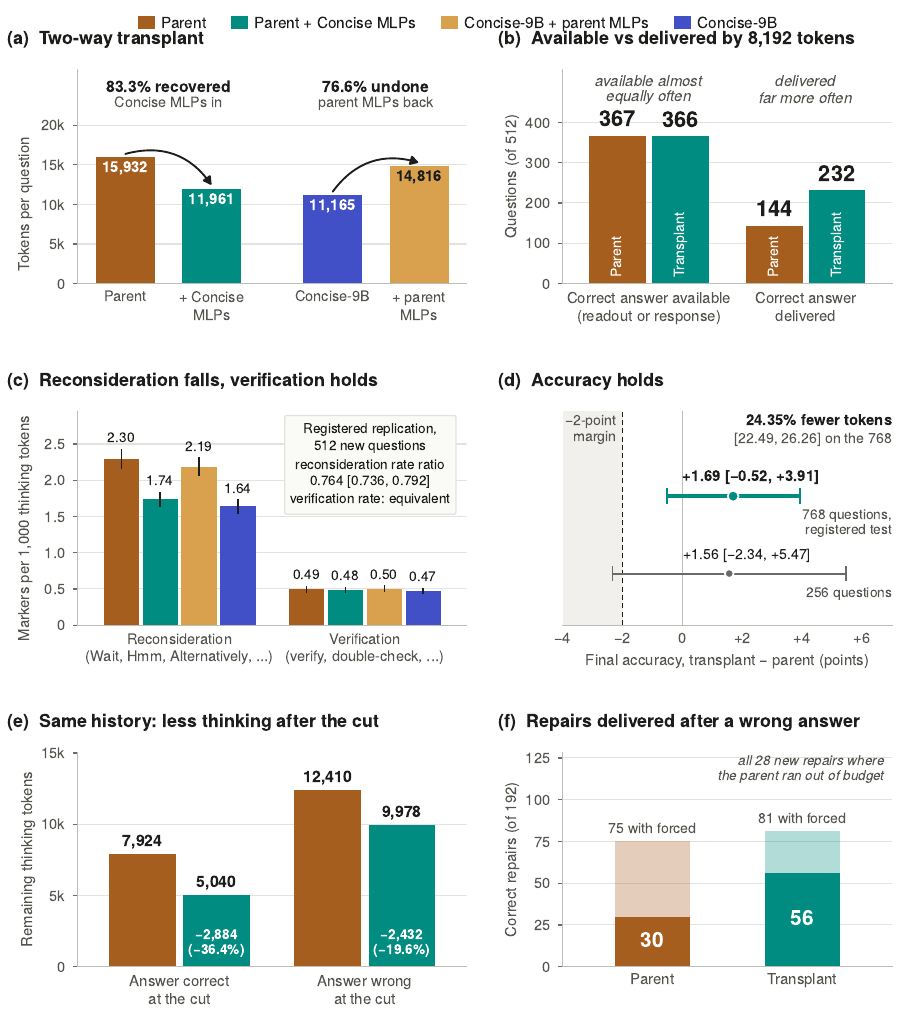}
\caption{\capt{Learned brevity travels with the feed-forward weights and delivers answers sooner.} Color follows the MLP weights: warm bars carry the parent's MLPs and cool bars Concise-9B's. \textbf{(a)}~Mean sampled tokens per question on 256 held-out questions. Copying Concise-9B's MLPs into the parent recovers 83.3\% of the donor's saving; restoring the parent's MLPs inside Concise-9B undoes 76.6\% of it. \textbf{(b)}~On 512 questions (the 256 of the main panel and 256 new ones), by 8,192 tokens: questions on which a correct answer was available in a forced readout or the final response, and correct answers delivered. \textbf{(c)}~Reconsideration and verification markers per 1,000 thinking tokens in the four cells of panel~(a), with 95\% question-bootstrap intervals; the box gives the registered replication on the 512 new questions. \textbf{(d)}~Final-accuracy difference between the transplant and the parent with 95\% paired intervals: the 256 questions alone, and the registered 768-question test with its $-2$-point margin and its token saving. \textbf{(e)}~Identical histories: remaining thinking after a cut at which the forced answer was already correct or wrong (96 saved histories, four continuations each), in tokens and as a share. \textbf{(f)}~Correct repairs after a wrong answer at the cut, delivered naturally (solid) and with forced final answers (pale). Panels (a)--(d) use one sample per question and model.}\label{fig:front}
\end{figure}

Our thesis is that a reasoning model trained to think less does not make its answer available sooner. Its answer settles at about the same depth; the trained model then delivers it sooner, with less reconsideration after it settles. That change is carried by its feed-forward (MLP) update, in both directions, with accuracy preserved on a registered test. Figure~\ref{fig:front} gives the evidence in six panels. We make four contributions.
\begin{enumerate}[leftmargin=1.6em]
\item \textbf{Two-way localization.} Copying the trained MLPs of every layer into the parent recovers 83.31\% of Concise-9B's token saving, and restoring the parent's MLPs inside Concise-9B undoes 76.59\% of it (Section~\ref{sec:control}). The same questions move in both directions, the effect is not a truncation artifact, it replicates on newly written problems, and at matched size MLP changes shorten reasoning more than attention changes. In a second lineage, trained by reinforcement learning, the swaps recover 83\% and undo 66\% of the donor's saving and carry its accuracy cost with it.
\item \textbf{Accuracy.} On a registered 768-question test the transplant changes final accuracy by $+1.69$ points [$-0.52$, $+3.91$], clearing a $-2$-point margin, while using about a quarter fewer tokens (Section~\ref{sec:accuracy}); on newly written problems that margin is not established.
\item \textbf{Delivered sooner, not available sooner.} The transplant's answer settles at about the same depth as the parent's, and it then delivers that answer sooner, including repairs from identical partial traces (Section~\ref{sec:delivered}). What falls is reconsideration language after the answer has settled, not verification (Section~\ref{sec:reopening}), and the update is not a stop switch (Section~\ref{sec:stop}).
\item \textbf{The limits of the patch.} The change is broad and compresses only partly: a rank-256 version keeps about two thirds of the saving, while small sparse edits do not shorten reasoning. Scaling it works in one direction only, and its effect depends on the model that receives it (Section~\ref{sec:patchlimits}).
\end{enumerate}

\section{Setup}\label{sec:setup}
\paragraph{Lineage.} Concise-9B descends from Qwen3.5-9B \citep{qwen} through two rounds of full-parameter supervised self-training of the text backbone on the model's own correct reasoning traces, selected for brevity \citep{lorup26}. The rounds took 133 and 147 optimizer steps. Training left the input embedding and the output head unchanged and gave 27.04\% of the text model's weights new values. The 96 MLP matrices hold 73.53\% of the squared update (Appendix~\ref{sec:update}).

\paragraph{Transplants.} Let $B$ and $C$ be the text-model parameters of the parent and of Concise-9B. For a parameter set $S$ with binary mask $M_S$, the forward hybrid takes $S$ from $C$ and everything else from $B$, and the reverse hybrid restores $S$ to the parent's values inside $C$:
\begin{equation}
H_S=B+M_S\odot(C-B),\qquad R_S=C-M_S\odot(C-B).
\end{equation}
Here $S$ is the gate, up and down projections of the MLPs, either in all 32 layers or in one half. The hybrids are built by copying stored tensors, so no difference is rounded. Unless stated otherwise, \emph{the transplant} is $H_S$ with the MLPs of all 32 layers (the parent with Concise MLPs), and \emph{the reverse hybrid} is $R_S$ with the same $S$ (Concise-9B with parent MLPs).

\paragraph{Panels.} The main panel has 256 held-out questions in four equal strata: competition mathematics from public MathArena \citep{balunovic25matharena}, MATH \citep{hendrycks21}, SuperGPQA \citep{du25} and MMLU-Pro \citep{wang24}. They come from the original Concise-9B evaluation and were excluded from training and from every edit search. A second panel of 512 new held-out questions, disjoint from the first and drawn from the same four sources, serves for replication. Together the two panels form the 768-question accuracy test. A third set of 256 newly written problems, 128 counterfactual twin pairs generated by a script from four families (paths, jobs, urns and patterns), contains items that cannot appear in any public pool; intervals on it resample whole twin pairs.

\paragraph{Decoding and scoring.} Each model answers each question once per sampling seed, with identical prompt tokens, per-question seeds and batch layout; the main panel and the newly written problems also have a second seed. Sampling is stochastic, with the parent's recommended thinking-mode settings (temperature 1, top-$p$ 0.95, top-$k$ 20, presence penalty 1.5) \citep{qwen}, and the budget is 32,768 tokens unless a cap of 8,192 is stated. These settings apply to the Qwen pair; the ShorterBetter pair keeps the settings of its authors' released evaluation code (temperature 0.9, top-$p$ 0.9) \citep{yi25shorterbetter} and the Llama pair uses temperature 0.6, top-$p$ 0.95 and top-$k$ 20. A \emph{natural} correct answer requires the model to close its thinking and answer correctly; \emph{final} correctness also scores a short forced answer to an unfinished trace, as in the original evaluation \citep{lorup26}. To date when an answer becomes fixed, we force a short answer from a model's own trace every 2,048 tokens. The \emph{stabilization point} is the earliest of these readouts after which every readout agrees with the final answer. Intervals are 95\% paired question-bootstrap percentiles \citep{efron79,efron93}, resampled within source (Appendix~\ref{sec:evaluation}).

\paragraph{Registrations.} The paired analysis of the 256 questions was registered before the outcomes it covers were scored. It includes the share of the donor's saving that each transplant recovers, and a $-2$-point margin on both accuracy measures. The 768-question test was frozen with the same margin before any answer to the 512 new questions was generated, after the 256-question result was known. The marker replication of Section~\ref{sec:reopening} was frozen after its answers were generated and before any of their thinking was decoded, with one amendment. Analyses we call exploratory were not registered.

\section{The feed-forward update controls length in both directions}\label{sec:control}
\paragraph{Forward and reverse.} On the 256 questions the parent sampled 15,932 tokens per question and Concise-9B 11,165 (Table~\ref{tab:reciprocal}). That saving, 29.92\% [26.81, 33.10], is the behavior we localize. With Concise-9B's MLPs, the parent sampled 11,961 tokens per question, which recovers 83.31\% [73.42, 94.24] of the donor's saving. With the parent's MLPs restored, Concise-9B sampled 14,816, which undoes 76.59\% [67.24, 87.21] of it. The MLP update is therefore sufficient for most of the saving and necessary for most of it. It moves length by a similar amount on either background: added to the parent it saves 3,972 tokens per question, and removed from the donor it costs 3,651. The rest of the saving, about a fifth, lies in the attention and normalization weights or in their interaction with the MLPs. Transplanting attention or normalization weights alone did not shorten long traces on the development panels (Appendix~\ref{sec:localization}).

\begin{table}[tb]\centering\footnotesize
\caption{\capt{Both lineages, all four cells.} Parent, the two MLP swaps and the trained donor. Qwen: 256 held-out questions, 32,768-token ceiling; the third block repeats the four cells on the 256 newly written problems (Section~\ref{sec:setup}). ShorterBetter: 128 mathematics problems (64 competition, 64 MATH), 16,000-token ceiling. Tokens per question include any forced final answer. \emph{Token saving}: for the donor, the share of the parent's tokens it saves; for the forward swap, the share of the donor's saving it recovers; for the reverse swap, the share it undoes (\%). \emph{By 8K} counts naturally completed correct answers within 8,192 generated tokens; natural and final are counts. $\Delta$ final is the paired final-accuracy difference to the parent in points. Intervals are 95\% paired question-bootstrap percentiles resampled within source (10,000 draws). Qwen accuracy intervals come from the registered four-cell analysis (the forward contrast's separately registered analysis gives [$-2.34$, $+5.47$]); ShorterBetter intervals from its registered four-arm analysis, except the donor's saving (same procedure) and the donor's accuracy difference (registered three-cell analysis).}\label{tab:reciprocal}
\setlength{\tabcolsep}{4.5pt}
\begin{tabular}{@{}lrlrrrl@{}}\toprule
Cell & Tokens/question & Token saving & By 8K & Natural & Final & $\Delta$ final [95\% CI]\\\midrule
\multicolumn{7}{@{}l}{\emph{Qwen3.5-9B $\rightarrow$ Concise-9B}}\\
Parent & 15,932 & --- & 63 & 186 & 199 & ---\\
Parent + donor MLPs & 11,961 & 83.3 [73.4, 94.2] & 112 & 196 & 203 & $+1.56$ [$-2.34$, $+5.86$]\\
Donor + parent MLPs & 14,816 & 76.6 [67.2, 87.2] & 74 & 192 & 199 & \phantom{+}$0.00$ [$-3.91$, $+3.91$]\\
Donor (Concise-9B) & 11,165 & 29.9 [26.8, 33.1] & 122 & 202 & 206 & $+2.73$ [$-1.17$, $+6.64$]\\\midrule
\multicolumn{7}{@{}l}{\emph{DeepSeek-R1-Distill-Qwen-1.5B $\rightarrow$ ShorterBetter-1.5B}}\\
Parent & 9,098 & --- & 58 & 63 & 65 & ---\\
Parent + donor MLPs & 2,946 & 83.0 [76.8, 89.0] & 48 & 48 & 48 & $-13.28$ [$-21.09$, $-5.47$]\\
Donor + parent MLPs & 6,604 & 66.4 [58.1, 75.2] & 60 & 68 & 68 & $+2.34$ [$-4.69$, $+9.38$]\\
Donor (ShorterBetter) & 1,682 & 81.5 [77.1, 85.6] & 35 & 36 & 36 & $-22.66$ [$-32.03$, $-14.06$]\\\midrule
\multicolumn{7}{@{}l}{\emph{Qwen3.5-9B $\rightarrow$ Concise-9B, 256 newly written problems}}\\
Parent & 24,020 & --- & --- & 203 & 241 & ---\\
Parent + donor MLPs & 17,493 & 88.5 [81.4, 95.8] & --- & 225 & 237 & $-1.56$ [$-5.08$, $+1.56$]\\
Donor + parent MLPs & 21,836 & 70.4 [63.4, 77.3] & --- & 219 & 238 & $-1.17$ [$-5.08$, $+2.73$]\\
Donor (Concise-9B) & 16,647 & 30.7 [28.5, 33.0] & --- & 232 & 239 & $-0.78$ [$-3.52$, $+1.95$]\\\bottomrule
\end{tabular}
\end{table}

\paragraph{The same questions move both ways.} The panel shares could come from different questions in each direction. Per question, the forward transplant's saving tracks the donor's own saving, with a Spearman correlation of 0.60 [0.49, 0.70]. The length that the reverse hybrid adds back tracks it too, at 0.65 [0.56, 0.72]. Each correlation pairs differences that share one model's trace, so sampling noise can inflate as well as attenuate it; we treat these exploratory correlations as descriptive. When the questions are grouped into quarters by the parent's own length, the transplant recovers between 74\% and 91\% of the donor's saving in every quarter (Appendix~\ref{sec:question_level}).

\paragraph{Not truncation.} Thirty-five parent traces reached the 32,768-token ceiling, against 22 for the transplant. Yet the saving does not come from the ceiling. On the 220 questions where both finished naturally, the transplant saved 3,977 tokens per question, the same as its 3,972 across all questions. Where the donor and the reverse hybrid both finished naturally, restoring the parent's MLPs added 3,614 tokens per question, against 3,651 overall.

\paragraph{Newly written problems.} The held-out questions come from public pools that pretraining may have touched. On 256 newly written problems from four mathematical families, the four cells reproduce the pattern (Table~\ref{tab:reciprocal}, third block): the forward swap recovers 88.5\% [81.4, 95.8] of the donor's saving and the reverse swap undoes 70.4\% [63.4, 77.3]. The forward swap used 27.2\% fewer tokens than the parent [24.6, 29.7] and delivered 225 correct answers naturally against 203.

\paragraph{A second lineage.} ShorterBetter-1.5B was trained by reinforcement learning to shorten the reasoning of DeepSeek-R1-Distill-Qwen-1.5B \citep{yi25shorterbetter,guo25deepseekr1}; we use the authors' released $\alpha = 2$ checkpoint.\footnote{\url{https://huggingface.co/Justin6657/SB_DS1.5B_alpha_2}} Table~\ref{tab:reciprocal} gives all four cells on 128 mathematics problems. The MLP swap recovers 83.0\% [76.8, 89.0] of the donor's saving, the same share as in Qwen3.5-9B, and restoring the parent's MLPs inside ShorterBetter undoes 66.4\% [58.1, 75.2]. On 256 newly written problems at 8,192 tokens the two shares are 97.4\% [95.7, 98.7] and 82.1\% [79.5, 84.7]. Unlike Concise-9B, ShorterBetter pays for its brevity in accuracy, 36 correct answers against the parent's 65, and that cost travels with the MLPs too: the forward swap lost answers (48 correct, $-13.28$ points [$-21.09$, $-5.47$]) and the reverse swap recovered them (68). Section~\ref{sec:reopening} shows what the swap removes in this lineage, and Appendix~\ref{app:supp} gives the next-token comparison and the reverse hybrid's own trade-off.

\paragraph{Most of the effect sits in the late half, which is also where the update is largest.} The trained MLPs of the last 16 layers alone recover 70.87\% [62.85, 78.72] of the saving. These are also exactly the 16 layers with the largest MLP updates. They hold 57.0\% of the squared MLP update, and no other set of 16 whole layers matches their update norm. Depth and update size are therefore confounded here, and the late-half result does not show that placement matters more than magnitude. The next paragraph separates the two.

\paragraph{Placement matters beyond magnitude.} A control separates placement from size: trained MLP weights from all 32 layers, matched to the late-half edit in the number of addressed and changed weights and in update norm. At 8,192 tokens on the 256 questions, with the interpretation recorded before either arm ran, the late half saved 7.52\% of the parent's tokens and the control 4.79\%, a difference of 2.74 points of the parent's token cost [0.93, 4.54]; final correct answers, 176 and 179, do not differ resolvably. The same amount of change saves about half again as much in the late layers, for this mask and budget. On the first predicted token, by contrast, most of the late half's advantage followed the number of changed weights (Appendix~\ref{app:supp}).

\paragraph{MLP changes shorten more than equally large attention changes.} A matched-size test asks whether a changed MLP weight matters more than a changed attention weight. We transplanted equal numbers of changed weights from each family, matched within each layer in count and in signed change magnitude; at the primary size, 598 million changed weights, the attention arm is the whole attention update and about a third of the MLP update. On the original 256 questions at 8,192 tokens the difference was unresolved (1.8 points [$-0.3$, $+3.9$]). A replication on the 512 new questions resolved it: the MLP subset saved 4.41\% of the parent's tokens [2.95, 5.86] and the attention subset 2.67\% [1.24, 4.07], a difference of 1.74 points [0.35, 3.15]; pooled over all 768 questions it is 1.77 [0.61, 2.95]. Final accuracy was not resolvably different (348 against 347 of 512). A registered confirmation on 1,024 further questions reproduced the ordering: the MLP subset saved 5.77\% of the parent's tokens and the attention subset 2.73\%, a difference of 3.03 points [1.92, 4.13]. Only 24 unused competition problems qualified; with the four benchmark families weighted equally, the difference is 2.58 points [1.56, 3.71]. Final accuracy again did not differ resolvably (784 against 792 of 1,024; $-0.8$ points [$-2.5$, $+1.0$]). At equal numbers and magnitudes of changed weights, MLP changes shorten reasoning more than attention changes, for these masks; attention changes also shorten it.

\paragraph{The down projections carry the largest single share.} Transplanting one projection type across all 32 layers at 8,192 tokens, only the down projections saved a resolved amount: 278 tokens per question [140, 422], 3.9\% of the parent's, or 45\% [25, 65] of the full swap's saving. The gate and up projections saved 47 and 92 tokens, neither resolved, and the down projections saved 232 [59, 407] and 186 [14, 365] tokens more than they did (simultaneous intervals). The three single-projection savings add to only about two thirds of the full swap's, so the projections act jointly. Down-only delivered 87 correct answers naturally against the parent's 71 and the full swap's 107; accuracy differences between projections are unresolved. Down projections alone also carry a substantial share in the reverse direction and in the second lineage: restoring the parent's down projections alone inside Concise-9B undid 32.8\% [17.2, 48.4] of its saving at 8,192 tokens, and ShorterBetter's trained down projections alone recovered 40.8\% [32.5, 48.3] of its saving in the parent.

\section{Accuracy}\label{sec:accuracy}
A shorter trace could cost answers. The registered test pooled the 256 questions with the 512 new ones and required the lower 95\% bound on the final-accuracy difference to clear $-2$ points. The transplant changed final accuracy by $+1.69$ points [$-0.52$, $+3.91$] and passed (Figure~\ref{fig:front}d), while using 24.35\% fewer tokens [22.49, 26.26]; naturally completed correct answers rose from 552 to 594. Pooling was chosen after the first 256 outcomes were known, and on those alone the interval [$-2.34$, $+5.47$] narrowly included larger losses. The 512 new questions therefore also stand alone: there final accuracy changed by $+1.76$ points [$-0.98$, $+4.49$] and natural accuracy by $+6.25$ [3.32, 9.18]. 

\paragraph{Second seed and newly written problems.} A second sampling seed on the 256 questions reproduced the saving, 24.9\% and 27.8\% on the two draws. Across both draws natural accuracy rose by 4.3 points [1.2, 7.6] and final accuracy changed by $+0.2$ [$-2.7$, $+3.1$], which does not exclude a small loss. On the 256 newly written problems, over two sampling seeds (512 draws), the transplant used 27.6\% fewer tokens [25.8, 29.3] and delivered 454 correct answers naturally against the parent's 410, but scored 473 against 481 once forced answers were counted ($-1.6$ points [$-3.9$, $+0.8]$); each seed showed the same four-answer gap. Preservation of final accuracy within two points is therefore not established on these problems.

The gain shows up early. By 8,192 tokens the parent had finished 63 correct answers on the 256 questions and the transplant 112 (Table~\ref{tab:reciprocal}). That is a gain of 19.14 points [14.06, 24.22] in budgeted accuracy. Among answers finished by then, 88.7\% of the parent's and 86.8\% of the transplant's were correct, so the transplant gains by finishing more answers, not by finishing them more accurately. Concise-9B finished 122 correct answers by that budget, and the reverse hybrid 74. Appendix~\ref{sec:transfer} gives the full accuracy results, including those of the late-half transplant, which was not part of the registered test.

\section{Delivered sooner, not available sooner}\label{sec:delivered}
A shorter trace has two possible explanations. The model could reach its answer sooner, or reach it at the same point and stop deliberating sooner. Forced readouts tell them apart, because they date the point after which a model's answer no longer changes. We call an answer \emph{available} when a forced readout can elicit it or the final response contains it; this measures what can be drawn out of the model, not what it has privately found.

\paragraph{The stabilization point barely moves.} On 256 questions independent of the main panel, we read out each model's answer from its own traces. The parent and the transplant reached their eventual stable answer at indistinguishable depths: before the stabilization point the parent thought for 5,940 tokens and the transplant for 5,941 (transplant minus parent $+1$ [$-779$, $+791$], with a readout every 2,048 tokens). After that point, the transplant spent 3,754 fewer thinking tokens [2,996, 4,533]. The readout barely depends on which model performs it: on 128 of these questions, letting the other model read the same 4,096-token prefix changed correctness on 3 of 256 prefixes (62 and 63 of 128 correct on parent-written prefixes, 63 and 65 on transplant-written ones). The effect of which model wrote the prefix was too imprecise to establish or exclude; its 95\% intervals reach $+7.8$ points, beyond a $\pm5$-point margin fixed before the crossed readouts were scored. On the main panel, with every scheduled readout complete, 76\% [59, 92] of the thinking tokens the transplant saved came after its answer had stabilized; the remaining quarter, about 990 tokens per question, came before it, so there the transplant's answer also settles somewhat earlier. Concise self-training was designed to remove exactly this slack. In the original evaluation, 86\% [83, 90] of the thinking tokens Concise-9B saved came after its answer had formed \citep{lorup26}. The saving also grows with depth into the trace (Appendix~\ref{sec:slack}).

\paragraph{Available versus delivered.} The cleanest separation comes from 512 questions, the 256 of the main panel and 256 of the new panel, at a budget of 8,192 tokens (Figure~\ref{fig:front}b). We call a correct answer \emph{available} if it appears by then in any forced readout or in the final response. We call it \emph{delivered} if the model has finished and answered correctly by then. A correct answer was available on 367 questions for the parent and on 366 for the transplant. Yet the transplant delivered 232 correct answers, against the parent's 144. Both 256-question cohorts, the main and the new, show the same pattern. At this budget the update does not make correct answers more available; it helps the model deliver the answers it already has.

\paragraph{Identical histories.} The two models can also continue the same partial reasoning (Figure~\ref{fig:front}e--f). These histories start where a forced readout already gives an answer, so the test concerns delivery, not discovery. We continued 96 saved histories, cut at 4,096 or 8,192 thinking tokens, four times each with both models. When the forced answer at the cut was already correct, the transplant used 36.4\% [31.2, 41.5] less remaining thinking, with the same final correctness (189 each). When it was wrong, the transplant used 19.6\% [14.5, 25.2] less and delivered 56 correct repairs in 192 continuations against the parent's 30 ($+13.5$ points [6.8, 21.4]). Relative to the remaining thinking, the saving was larger after a correct answer, by 16.8 points [9.1, 23.9]; in tokens the two savings, 2,884 and 2,432, do not differ resolvably (difference 452 [$-353$, $+1{,}222$]). All 28 new repairs came from continuations in which the parent ran out of budget, and with forced final answers the counts were 81 and 75 ($+3.1$ points [$-1.6$, $+8.9$]). On identical histories the edit delivers repairs sooner; whether it repairs more is open (Appendix~\ref{app:supp}).

\section{What falls: reconsideration, not verification}\label{sec:reopening}
If the transplant's answer settles at about the same depth and it then thinks less, what does it stop writing? We decoded the thinking of all four cells on the 256 questions and counted two kinds of lexical markers. Reconsideration markers are phrases such as \emph{Wait}, \emph{Hmm}, \emph{Hold on}, \emph{Alternatively} and \emph{On second thought}. Verification markers are phrases such as \emph{verify}, \emph{double-check} and \emph{Let me check}. Appendix~\ref{sec:slack} lists the full patterns and per-cell counts.

\paragraph{Reconsideration follows the MLPs.} The transplant used 44.5\% fewer reconsideration markers than the parent, 15.5 fewer per trace [13.4, 17.7]. Its thinking fell by only about 27\%. Restoring the parent's MLPs inside Concise-9B added 13.8 back [12.1, 15.6]. The rate per thousand thinking tokens fell from 2.30 in the parent to 1.74 in the transplant (Figure~\ref{fig:front}c), so reconsideration fell faster than length. On 256 further questions with complete readouts, 3,034 of the 3,801 removed reconsideration markers, 80\% [65, 97], came after the answer had stabilized. The markers measure a change in how the model writes, not proof that a given \emph{Wait} marks a revision: readout intervals in which the answer actually changed did not contain reliably more of them than intervals in which it held, in either model.

\paragraph{Verification does not.} The verification rate stayed near 0.5 per thousand thinking tokens in all four cells. Verification therefore fell only in proportion to length. The transplant keeps checking at the parent's rate but writes far less reconsideration, most of it after its answer has settled.

\paragraph{A registered replication.} The analysis above was exploratory, so we registered a replication on the 512 new questions, freezing the marker definitions, the stabilization rule, the statistics and three endpoints after those answers had been generated and before any of their thinking was decoded. One amendment, recorded before any endpoint was computed, let the script skip a secondary analysis whose inputs had not yet arrived. All three endpoints held. Reconsideration fell by 16.2 markers per trace [14.4, 18.1], from 37.3 to 21.0, and its rate by a ratio of 0.764 [0.736, 0.792], against 0.758 on the first panel. The verification rate was equivalent within the registered margin of $\pm$0.10 per thousand tokens by two one-sided tests \citep{schuirmann87} (90\% interval for the difference [$-0.012$, $+0.024$]).

This refines the trace analysis of ShorterBetter, whose authors report that their 7B model spends a smaller share of its reasoning on verification and self-correction and on exploring alternatives than its parent does \citep{yi25shorterbetter}. In our lineage the alternatives go and the verification rate stays. In ShorterBetter's lineage verification goes too: it falls from 0.375 to 0.170 markers per thousand thinking tokens in the donor and to 0.217 in the forward swap, and accuracy falls with it (Table~\ref{tab:reciprocal}). Across the two lineages the MLP update carries what training taught. Concise self-training removed reconsideration, kept checking and kept accuracy; ShorterBetter's training removed both and lost accuracy. Two lineages cannot show that keeping verification is what preserves accuracy, but they are consistent with it. The markers are lexical proxies, and each trace is a single sample.

\section{Not a stop switch}\label{sec:stop}\label{sec:slack_stop}
The simplest mechanism for shorter traces would be a stronger urge to close the reasoning once the answer is settled. The trained MLPs do the opposite. At matched interior positions of naturally correct development traces, the transplant lowered the log probability of the closing token \texttt{</think>} by 1.64 nats [1.02, 2.27] after the answer had stabilized. While the model was still working, it lowered it by 2.04 nats [1.34, 2.72]. On a separate set of 128 questions, at four early positions, the transplant gave \texttt{</think>} about 0.12 times the parent's probability on the same text. Pushing the parent toward closing does not reproduce the effect either: adding two nats to the closing token's logit during decoding left the mean thinking length on 16 long development questions at 22,025 tokens, against the parent's 22,039 (Appendix~\ref{app:screens}). At the start of generation, nearly all of the donor's change concerns which continuing token comes next. Collapsing the vocabulary into closing, end-of-text and other tokens keeps only $8.15\times10^{-7}$ of the donor-to-parent divergence (Appendix~\ref{sec:kl}).

\paragraph{A lens is not a trajectory.} The learned brevity changes the path, not the stop decision at a fixed state, and fixed-prefix measurements can mislead about the path. On identical early parent prefixes of 128 held-out questions, the transplant raised the logits of reconsideration words by 0.22 and lowered the closing token's by 0.32. Read as a lens, this predicts more reconsideration. Yet in its own traces the transplant used slightly fewer reconsideration markers in the first 2,048 thinking tokens: 1.51 against the parent's 1.68 per thousand. A local change in token preference does not predict the trajectory it produces. All fixed-prefix measurements here use parent text, which is off-policy for the transplant; the behavioral evidence is the generated traces of Sections~\ref{sec:delivered} and~\ref{sec:reopening}.

\section{The limits of the patch}\label{sec:patchlimits}
\paragraph{The dial turns one way.} Scaling the stored MLP update by a factor $\alpha$ gives a family of edits, which we compared at a true 8,192-token ceiling on the 256 questions. The full edit ($\alpha=1$) used 8.81\% fewer tokens than the parent. It finished 107 naturally correct answers against the parent's 71. Doubling the edit saved 12.78\% of tokens, but its accuracy interval reaches $-5.47$ points, so it fails the two-point criterion. Subtracting the update ($\alpha=-1$) did not lengthen reasoning at this cap. It lowered final correct answers from 177 to 163, a change of $-5.47$ points [$-10.16$, $-1.17$]. More of the update buys more brevity at growing risk, and less of it costs accuracy without buying thought. On hard problems the 8,192-token cap censors the negative direction.

\begin{figure}[t]
\centering\includegraphics[width=\linewidth]{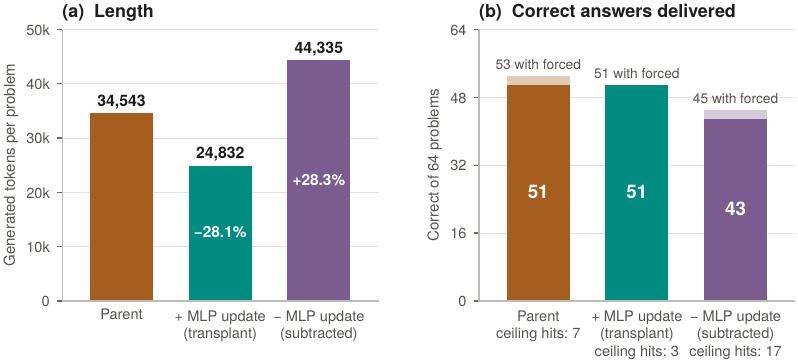}
\caption{\capt{Adding the update shortens reasoning; subtracting it lengthens reasoning and delivers fewer answers.} Sixty-four competition-mathematics problems with an uninterrupted 65,536-token budget, one sample per problem, identical prompts and seeds. (a) Generated tokens per problem: the transplanted MLP update cuts them by 28.1\% and subtracting it adds 28.3\%. (b) Correct answers delivered naturally (solid) and recovered only by a forced final answer (pale), with the number of traces that hit the ceiling. The transplant delivers as many correct answers as the parent with about a quarter fewer tokens; the subtracted edit thinks longer and delivers fewer. A second panel of 128 new problems replicates this (Section~\ref{sec:patchlimits}).}\label{fig:competition}
\end{figure}

\paragraph{Where long reasoning pays.} With room to think, the negative direction lengthens reasoning without improving it (Figure~\ref{fig:competition}). On 64 competition-mathematics problems with an uninterrupted 65,536-token budget, subtracting the update raised thinking tokens by 29.7\%, hit the ceiling 17 times against the parent's 7, and delivered 43 correct answers against 51 (paired interval $-23.4$ to $-1.6$ points; exact $p = 0.057$). On a second panel of 128 new competition problems it lengthened thinking by 33.6\% [26.4, 41.8] and delivered 84 correct answers against 96 ($-9.4$ points [$-16.4$, $-2.3$]; exact $p = 0.029$). The gap was largest at intermediate budgets and narrowed as the budget grew; with forced final answers the counts were 98 and 101, a difference this panel does not resolve. On that panel the subtracted model reaches most of the same answers, but later; on the first panel it also scored fewer with forced answers (45 against 53). The full edit, by contrast, delivered 51 correct answers naturally on the first panel, the same as the parent, with 28.11\% fewer tokens [20.56, 34.99]. The thinking that the update removes therefore behaves largely as slack: removing it left naturally delivered answers unchanged on the first panel (51 against 51), and adding more of it delays answers past the budget (details in Appendix~\ref{app:supp}).

\paragraph{The effect depends on the recipient.} The patch ships as a 1.02 GB lossless package that reproduces all 427 target tensors from the public parent (Appendix~\ref{app:construction}). We installed it into two independent fine-tunes of the same parent. In Qwick-3.5-9B, whose author shortened its reasoning with an attention-only adapter merged into the weights \citep{horiuchi26qwick}, it cut thinking tokens on 128 Japanese questions from JMMLU \citep{yin24jmmlu} by 15.3\% [1.9, 26.9]; accuracy by the committed letter was 109 against Qwick's 108 ($+0.8$ points [$-3.9$, $+5.5$]), but answers in the requested format fell from 86 to 69 because the patched model more often explained its answer after thinking. In Qwen3.5-9B-Neo, a community fine-tune on reasoning-distillation and competitive-programming data \citep{jackrong26neo}, it raised generated tokens on the 256 questions by 1.31\% at 8,192 tokens, against an 8.81\% saving on the parent, a gap of 10.13 points [5.70, 14.85]. A shared parent makes the patch installable; its effect depends on the model that receives it.

\paragraph{The change is broad and compresses only partly.} The transplant changes 1.82 billion weights. A rank-256 factorization of each MLP update keeps only 34.5\% of its squared norm, yet much of the effect. Applied in place of the full update at the 32,768-token ceiling, it used 13,213 tokens per question against the parent's 15,932 and the full edit's 11,961. It kept 68.5\% [58.0, 79.6] of the full edit's saving, with final accuracy $+0.8$ points against the parent [$-3.5$, $+5.1$]. The rank was chosen at 8,192 tokens on the same 256 questions, before these results were seen, and the factorization still stores 403 million parameters. The 10\% of feed-forward channels with the largest changes carry 16.7\% of the squared norm. The small edits failed. An activation-informed edit of 518,958 weights, fixed before evaluation, did not detectably change thinking length on the 256 questions (ratio to the parent 1.0085 [0.9760, 1.0420]) (Appendix~\ref{sec:independent}). Sparse writes reproduced the local MLP response only as a shared shift (Appendix~\ref{sec:sparse}). Table~\ref{tab:summary} in Appendix~\ref{app:overview} lists every intervention.

\paragraph{A third lineage gave no test.} DeepSeek-R1-Distill-Llama-8B \citep{guo25deepseekr1} and its CRISP fine-tune (the released v2 checkpoint\footnote{\url{https://huggingface.co/pb09204048/CRISP-DeepSeek-R1-Distill-Llama-8B-v2}}) \citep{sang26crisp}, trained for concise reasoning, offered a Llama-family pair. Under our protocol, on the same 128 mathematics problems at 16,000 tokens, the donor used 7.9\% more tokens than its parent [0.3, 16.8], so there was no saving to transfer (Appendix~\ref{app:supp}). The transplant result therefore rests on the two Qwen-derived lineages.

\paragraph{Rounding.} Both checkpoints store BF16 weights, and 55.66\% of the changed MLP weights moved by exactly one representable step, so every norm-based share partly reflects the size of the weights that changed (Appendix~\ref{sec:update}).

\paragraph{Scope.} The main generation evidence comes from one donor lineage at a 32,768-token ceiling, with two samples per question on the main panel and the newly written problems and one elsewhere; ShorterBetter adds a second, Qwen-derived lineage, and a Llama-family donor did not shorten under our protocol. The main questions were withheld from training and edit search but come from a public pool; on newly written problems the transfer replicates, though the four problem families' general structure may be familiar to the models.

\section{Related work}\label{sec:related}
\paragraph{Overthinking and efficient reasoning.} Reasoning models spend many tokens on problems they have already solved \citep{chen24overthinking}, and a large literature trains, prompts or steers them to think less \citep{sui25stop}. Self-training on a model's own brief, correct samples shortens reasoning \citep{munkhbat25concise}, and concise self-training applies it to remove this slack from a thinking model \citep{lorup26}. ShorterBetter shortens reasoning with reinforcement learning \citep{yi25shorterbetter}. CoT-Valve learns a tunable direction in parameter space that sets chain length \citep{ma25}, MixReasoning switches the strength of a concise LoRA during decoding \citep{lu26}, and Fisher-information-guided merging sets a separate merging coefficient for each layer of a base and a long-reasoning model \citep{xia26}. These methods fit or train a new control. We instead locate the control that training already produced, and ask what it removes.

\paragraph{Task arithmetic and model diffing.} The difference between a fine-tuned checkpoint's weights and those of its parent is a task vector \citep{ilharco23}. Interpolating instruct and thinking checkpoints of Qwen3-4B identifies middle and late layers and feed-forward modules as important for eliciting thinking \citep{wu25}. Sparse adapters fitted to differences in MLP computation link some features to hesitation tokens \citep{hu26}, and layer-span grafting moves reasoning-trained layers into instruction-tuned hosts \citep{lee26}. Our reciprocal transplants test one trained change on both backgrounds without fitting an auxiliary model.

\paragraph{Direct weight editing and weight-space programming.} Rank-one editing writes associations into MLP weights \citep{rome22}. ThinkEdit edits attention-head output projections to lengthen overly short reasoning \citep{sun25}, and the halt vector internalizes a halting intervention in an attention-only low-rank adapter \citep{jayabahu26}. In weight-space programming, a language model reads and writes another network's weights directly; in one experiment it subtracted a single loop direction from 64 MLP down-projection columns in each of two layers of Qwen3.5-0.8B, a model whose reasoning loops extensively \citep{takehi26,takehiLogs}. Our results mark a boundary for that program: in a 9B model whose brevity was learned rather than written, the change is broad, and the small sparse edits we tried did not reproduce it.

\section{Conclusion}\label{sec:conclusion}
A reasoning model trained to think less did not make its answers available sooner; it learned to deliver them sooner, with less reconsideration once they had settled. That change is carried mostly by its feed-forward update: moving the trained MLPs into the parent recovers most of the saving with accuracy intact on the registered test, and restoring the parent's MLPs in the trained model undoes most of it. At matched size, MLP changes shorten reasoning more than equally large attention changes, and in a second lineage the same swaps move both the brevity and its accuracy cost. The change is broad and depends on its recipient, so learned brevity can be transplanted within a lineage but cannot yet be written as a small program \citep{takehi26}.

\section*{Acknowledgements}
The author is not a native English speaker and used AI writing assistance to help write this paper; AI coding assistants were also used to implement and run experiments under the author's direction. The research, including its questions, design, decisions and conclusions, is the author's own, and the author takes full responsibility for the content.

\section*{Reproducibility}
Concise-9B, a lossless patch that rebuilds the all-layer MLP transplant from the public Qwen3.5-9B, and the companion dataset are released at \href{https://huggingface.co/Boesgaard/Concise-9B}{\nolinkurl{huggingface.co/Boesgaard/Concise-9B}}, \href{https://huggingface.co/Boesgaard/Concise-9B-MLP-patch}{\nolinkurl{huggingface.co/Boesgaard/Concise-9B-MLP-patch}} and \href{https://huggingface.co/datasets/Boesgaard/delivered-sooner}{\nolinkurl{huggingface.co/datasets/Boesgaard/delivered-sooner}}. The dataset includes per-question endpoint extracts, source hashes and the scripts for the paired bootstrap estimates, figures and tables, including the script that draws Figure~\ref{fig:front} from the recorded results. The experiment archive additionally records prompts, seeds, checkpoint definitions, registrations, execution logs and generation outputs. Reproducing the reported panel summaries from the extracts requires no inference.

\bibliographystyle{plainnat}
\bibliography{references,references10}

\clearpage
\appendix

\section{Only whole-MLP transplants move generation length}\label{app:overview}
Table~\ref{tab:summary} summarizes every intervention on the 256-question panel. Only edits built from the whole trained MLP update change generation length: the transplants and the update's rank-256 factorization. The compact edits, with at most 8.2 million changed weights, either were not generated or left length unchanged. The remaining appendices give the full results, ordered as in the main text.

\begin{table}[tb]\centering\footnotesize
\caption{Main interventions and their measured effects. Changed weights are BF16 entries, in millions, that differ from the parent. The generation columns compare each checkpoint with the parent on 256 held-out questions (one sample per question, 32,768-token budget): the share of the donor's sampled-token saving that it recovers, and its difference in final accuracy, with 95\% paired question-bootstrap intervals stratified by source. KL removed is the share of donor-to-parent next-token divergence removed at shared parent prefixes, deep in 48 reasoning traces and over the first 128 thinking tokens of the 256 questions (Section~\ref{sec:kl}). Both shares are 100 by definition for the donor. A dash marks a test that was not run. $^a$The same 128 columns as the activation edit, with a random direction of matched update norm. $^b$Concise-9B with the parent's MLPs restored in all 32 layers; it keeps 23.4\% of the saving, so restoring the MLPs undoes the other 76.6\% (Section~\ref{sec:transfer}). $^c$64 fitted parent down-projection columns in each of the 32 layers (Section~\ref{sec:sparse}). $^d$The rank-256 factorization of every MLP update (402.7 million factor parameters; changed BF16 entries not counted), same questions and budget; it keeps 68.5\% [58.0, 79.6] of the full MLP transplant's saving. Its rank was chosen at 8,192 tokens on these questions before the 32,768-token results were seen.}\label{tab:summary}
\setlength{\tabcolsep}{4.5pt}
\begin{tabular}{@{}lrllll@{}}\toprule
& Changed & \multicolumn{2}{c}{Generation, 256 questions} & \multicolumn{2}{c}{KL removed (\%)}\\\cmidrule(lr){3-4}\cmidrule(l){5-6}
Intervention & weights (M) & Saving recovered (\%) & Final accuracy (pp) & Deep & Early\\\midrule
Concise-9B (donor) & 2,421.3 & 100 & +2.7 [$-$1.2, +7.0] & 100 & 100\\
Trained MLPs 0--31 & 1,821.7 & 83.3 [73.4, 94.2] & +1.6 [$-$2.3, +5.5] & 90.8 [89.1, 92.1] & 96.9 [96.6, 97.2]\\
Trained MLPs 16--31 & 923.8 & 70.9 [62.9, 78.7] & $-$1.2 [$-$5.9, +3.5] & 72.2 [66.8, 76.8] & 83.9 [82.4, 85.4]\\
Rank-256 MLP update$^d$ & -- & 57.0 & +0.8 [$-$3.5, +5.1] & -- & --\\
Concise-9B, parent MLPs$^b$ & 599.6 & 23.4 [12.8, 32.8] & 0.0 [$-$3.9, +3.9] & -- & 20.9 [19.7, 22.1]\\
Joint sparse program$^c$ & 8.2 & -- & -- & -- & 20.9 [19.3, 22.5]\\
Activation edit & 0.5 & $-$2.8 [$-$14.1, 7.2] & +1.2 [$-$2.7, +5.1] & -- & --\\
Random direction & same$^a$ & $-$7.1 [$-$20.5, 5.4] & +2.0 [$-$2.3, +6.3] & -- & --\\
\bottomrule\end{tabular}
\end{table}

\section{Most of the trained update lies in the MLPs, spread thinly}\label{sec:update}
Full-parameter supervised self-training of the text backbone produced an intermediate checkpoint in 133 optimizer steps, then Concise-9B in a further 147. The rounds used 14.7 and 15.1 million target tokens, respectively \citep{lorup26}. With $B$, $C_1$ and $C$ denoting the parent, intermediate and final weights, we summarize the full donor update $C-B$ separately from the agreement between its consecutive components $C_1-B$ and $C-C_1$.

Across all 427 text-model tensors, 2,421,325,545 of 8,953,803,264 coordinates (27.04\%) had different numerical values in parent and donor. The two checkpoints had identical values throughout the input embedding and output head. The 96 MLP matrices contain 53.96\% of the coordinates and 73.53\% of the squared update norm. Linear-attention weights account for a further 19.94\%, full-attention weights for 6.26\%, and normalization for 0.26\%. The relative change $\|C-B\|_F/\|B\|_F$ was 0.1313\% across the entire model.

Each half of the network contains 2,415,919,104 MLP weight coordinates. The relative change was 0.1748\% in layers 0--15 and 0.1851\% in layers 16--31. The MLP update grows with depth. Every one of the 16 late layers has a larger squared MLP update than any early layer (smallest late layer 0.0718, largest early layer 0.0686), so layers 16--31 are exactly the 16 layers with the largest updates, and they hold 57.0\% of the squared MLP update. No other set of 16 whole layers reaches the late half's update norm. Within layers the change is spread thinly: across all 393,216 feed-forward channels, counting each channel's gate row, up row and down column, the 1\% with the largest change hold 2.9\% of the squared update, the top 10\% hold 16.7\% and the top half 59.0\%. The cosine between the two successive updates was 0.0501 in the early half and 0.1315 in the late half. Among late projections it was largest for down (0.1923), followed by up (0.1112) and gate (0.0800). Each cosine concatenates all coordinates in the designated matrices before taking a dot product. The intermediate weights were unavailable for this re-analysis, so we recomputed the group statistics from the original audit's per-tensor dot products and squared norms. Reading the update locates where training moved the weights; the transplants below measure what those weights do.

\paragraph{Much of the update is one rounding step.} Both checkpoints store BF16 weights. Across all 96 MLP matrices, 55.66\% of the weights that changed moved by exactly one representable BF16 step, and these single steps carry 48.94\% of the squared update. A one-step change is larger where the weight itself is larger, so the update's norm, and every share of it quoted here, partly reflects the magnitude of the weights that changed as well as how far training moved them. Counts of changed entries give a second measure of footprint: 1.82 billion in all 96 MLP matrices and 923.8 million in the late half. The same rounding makes fractional edits land unevenly. Adding a quarter of the MLP update to the BF16 parent realizes only 0.13 of it, and requested strengths of 0.45, 0.50 and 0.55 realize 0.24, 0.50 and 0.76, so a dose experiment must be read against the realized projection rather than the requested coefficient. Whole-update edits are unaffected: requested strengths of $-1$ and $+2$ realize $-0.997$ and $1.997$.

\section{The evaluation holds questions, seeds and serving fixed}\label{sec:evaluation}\label{sec:interventions}
\paragraph{Transplant construction.} The hybrids $H_S$ and $R_S$ of Section~\ref{sec:setup} are built by copying donor tensors at their stored precision. The transplant equation describes parameter selection and avoids dependence on how a nearly cancelling difference rounds.

For the feed-forward sublayer, $S$ includes the gate, up and down projections together. Each candidate changes either all 32 MLPs or one contiguous half (zero-based layers 0--15 or 16--31). Each half selects 48 matrices spanning 2.416 billion parameter entries; these counts measure the footprint of the intervention, and individual donor entries can equal the parent's value. Further transplants isolate the linear-attention parameters, full-attention parameters and normalization tensors. An export control reproduces 48 small dtype conversions using the parent's values. The component naming and exact checkpoint identifiers are recorded with the experiments.

\paragraph{The 256-question panel.} The main panel fixes 256 questions in equal strata of competition mathematics from public MathArena \citep{balunovic25matharena}, MATH \citep{hendrycks21}, SuperGPQA \citep{du25} and general retention (MMLU-Pro) \citep{wang24}. The parent, the two MLP transplants, Concise-9B, the activation-informed edit and its matched random control all use identical prompt IDs, per-question seeds, sample order, batch geometry and a 32,768-token generation budget. The registered analysis uses ratios of mean tokens and paired differences in natural and final correctness, resampling questions within source strata. A lower 95\% bound above $-2$ percentage points on both accuracy measures is required for an accuracy-preservation claim. The panel is a subset of the original Concise paper's final 8,983 held-out problems \citep{lorup26}: reapplying that paper's exclusion and duplicate rules matched all 256 questions by source set and problem ID. Question selection excluded known training and edit-localization items, and all generations are new. Public pretraining overlap is unknown. The first 64 questions in the panel's fixed order were designated in advance for forced readouts.

\paragraph{Development panels.} Before the main panel, two development panels located the effect (Appendix~\ref{sec:localization}). The long panel contains six MATH problems, eight SuperGPQA questions and two MMLU-Pro questions, selected for long historical parent traces within fixed topic quotas, with fresh native generations capped at 32,768 new tokens. The retention panel contains 18 MMLU-Pro questions at an 8,192-token cap. Two questions appear in both. The results describe these two fixed settings, and differences between them reflect problem selection as well as generation budget.

\paragraph{Generation and scoring.} Each comparison uses one sample per question and checkpoint, identical prompt token IDs and per-question seeds, and a fresh vLLM engine \citep{kwon23vllm} on a single B200. Sampling uses temperature 1, top-$p$ 0.95, top-$k$ 20 and presence penalty 1.5. Batch membership and order are fixed within a panel. A repeated run of the unchanged parent reproduced every native and forced token sequence on both development panels, and the export control matched the parent outputs. Technical repetitions serve as numerical checks and add no independent questions to the estimates.

For each native trajectory, $T$ counts tokens preceding the thinking-close marker, or all native tokens if the marker is absent. Length ratios are ratios of panel means, $\bar T(H_S)/\bar T(B)$; they include every question and measure tokens at the specified cap. Sampled tokens count every generated token, including any forced final answer. We score \emph{natural correctness} when the model closes its thinking segment, finishes its answer and earns credit under the original scorer. We also report \emph{final correctness} under the Concise paper's convention, which can append a fixed answer cue and sample a greedy answer of at most 64 tokens to an unfinished trajectory. Both metrics use every expected question in the denominator.

\paragraph{Answer stability.} To measure when the eventual answer becomes recoverable, we apply the forced-readout procedure of \citet{lorup26} to saved native trajectories. Starting at token 2,048, we query the same checkpoint at 2,048-token intervals, omitting cuts within 1,024 tokens of the end. A readout elicits a greedy answer of up to 48 tokens from the fixed prefix. Working backward from the final answer, we find the earliest grid point after which all readouts agree with that answer under the paper's equality rule. A trace with no matching terminal run receives a fixed point at its full thinking length. This retrospective quantity can also measure the stability of a wrong answer.

\paragraph{Uncertainty.} We resample paired questions 10,000 times to obtain percentile intervals, keeping every checkpoint's output for a question together. On the 256-question panel the registered analysis resamples within each source stratum. The development-panel intervals describe variation among the observed questions, with one sampling seed per item and no adjustment for multiple comparisons; repeated inspection, adaptive selection of candidates and selection for historical length limit their generalization.

\section{Both MLP transplants shorten every source and finish more answers early}\label{sec:transfer}
We generated one answer per question from five checkpoints on the same 256 questions: the parent, the parent with the trained MLPs of all 32 layers, the parent with the trained MLPs of layers 16--31, the fully trained Concise-9B, and Concise-9B with the parent's MLPs restored in all 32 layers (Table~\ref{tab:independent}). The parent sampled 4,078,679 tokens and the donor 2,858,154, a saving of 1,220,525 tokens or 29.92\% [95\% paired interval 26.81, 33.10]. This difference defines the behavior to be localized. With all 32 trained MLPs the parent sampled 3,061,916 tokens, 24.93\% fewer [21.77, 28.12]; its 1,016,763 saved tokens are 83.31\% [73.42, 94.24] of the donor's saving. With the trained MLPs of layers 16--31 it sampled 3,213,722, 21.21\% fewer [18.18, 24.33]; its 864,957 saved tokens are 70.87\% [62.85, 78.72] of the donor's saving. Each share divides paired changes in total tokens, with every checkpoint's answer to a question kept together in each resample. For thinking tokens alone the shares were 82.56\% [72.68, 93.46] and 70.32\% [62.43, 78.04].

Most of the effect sits in the layers with the largest updates, which are the late ones. Adding the trained MLPs of layers 0--15 to the late transplant saved a further 593 generated tokens per question [77, 1,088]. Depth and update size coincide here: layers 16--31 are exactly the 16 layers with the largest MLP updates and hold 57.0\% of the squared MLP update (Section~\ref{sec:update}), and no other set of 16 whole layers matches their update norm. The late-versus-early contrast therefore cannot by itself separate where the change sits from how large it is. Even with all 32 trained MLPs the parent generated 796 more tokens per question than the donor [260, 1,342], so the trained attention and normalization weights, alone or through their interaction with the MLPs, account for the rest. Both transplants reduced mean sampled tokens in every source stratum: the all-layer transplant to between 0.636 (MATH) and 0.844 (competition mathematics) of the parent's tokens, the late-half transplant to between 0.674 and 0.856. They shortened thinking on 200 and 204 of the 256 questions, respectively.

\paragraph{Restoring the parent MLPs undoes most of the saving.} The reverse transplant tests necessity. Restoring the parent's gate, up and down projections in all 32 layers of Concise-9B raised its total to 3,792,909 sampled tokens, 3,651 more per question than the donor [3,143, 4,193]. This undoes 76.59\% [67.24, 87.21] of the donor's saving, or 76.15\% [66.79, 86.60] in thinking tokens; the reverse model still used 1,116 fewer tokens per question than the parent [573, 1,657]. Table~\ref{tab:reciprocal} lays out all four combinations of MLP and non-MLP weights. The MLP update moves length by a similar amount on either background: it saved 3,972 tokens per question when added to the parent and 3,651 when removed from the donor, a difference of 320 [$-349$, $+1{,}005$] whose sign is unresolved. Relative to the donor, the reverse model gained 12 final answers and lost 19. Together the two directions give causal control of length by the MLP update, sufficient for about 83\% of the saving and necessary for about 77\%. The rest, 17\% and 23\% in point estimate, lies outside the MLPs or in their interactions with the attention and normalization weights. The two shares' intervals overlap widely, so we do not interpret the gap between them.

\paragraph{Attention and normalization changes do little on their own.} On the development panels (Appendix~\ref{sec:localization}), transplanting the trained full-attention or linear-attention weights left long-panel thinking at 1.01 and 1.07 times the parent's, and the normalization transplant gave 0.88 on the retention panel but 1.09 on the long panel, while all 32 trained MLPs recovered 84\% of the donor's decrease on the 16 long questions. On the same long questions, restoring the parent MLPs in Concise-9B had lengthened its mean thinking from 13,897 to 20,012 tokens, by 6,115 [3,767, 8,475]. Section~\ref{sec:kl} shows the same pattern in next-token predictions on all 256 questions.

\begin{table}[tb]\centering\small
\caption{Fresh generations on 256 held-out questions from the original donor evaluation, one per question and checkpoint, in fixed batches of 16. Sampled and thinking are mean token counts; sampled includes any forced final answer. Natural and final are correct answer counts over all 256 questions. At cap counts native trajectories that reached the 32,768-token limit.}\label{tab:independent}
\begin{tabular}{@{}lrrrrr@{}}\toprule Checkpoint & Sampled & Thinking & Natural & Final & At cap\\\midrule
Qwen3.5-9B (parent) & 15,932 & 15,181 & 186 & 199 & 35\\
Trained MLPs 0--31 & 11,961 & 11,120 & 196 & 203 & 22\\
Trained MLPs 16--31 & 12,554 & 11,722 & 190 & 196 & 21\\
Concise-9B (donor) & 11,165 & 10,262 & 202 & 206 & 16\\
Concise-9B, parent MLPs 0--31 & 14,816 & 14,008 & 192 & 199 & 24\\
\addlinespace
Activation edit & 16,068 & 15,310 & 187 & 202 & 37\\
Random direction & 16,271 & 15,526 & 181 & 204 & 41\\
\bottomrule\end{tabular}
\end{table}

\begin{figure}[tb]
\centering\includegraphics[width=.99\linewidth]{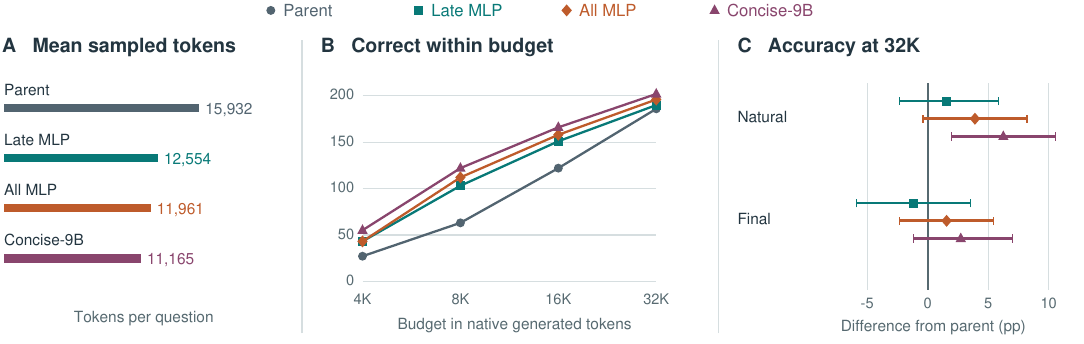}
\caption{Parent, late-half (layers 16--31) and all-layer MLP transplants, and fully trained Concise-9B on the same 256 questions. A, mean sampled tokens including any forced final answer. B, counts of naturally completed correct answers at four nested token budgets. C, paired accuracy differences relative to the parent at 32,768 tokens, with 95\% source-stratified question-bootstrap intervals. One generation per question and checkpoint.}\label{fig:budget}
\end{figure}

\paragraph{Correct answers across the generation budget.} At 8,192 tokens the parent, late-half transplant, all-layer transplant and donor had finished 63, 103, 112 and 122 correct answers. Relative to the parent, the two transplants raised the share of questions answered correctly within that budget by 15.63 percentage points [10.55, 20.70] and 19.14 [14.06, 24.22]. These counts use prefixes of the same stored trajectories and require natural completion within budget (Figure~\ref{fig:budget}). The four models also produced 8, 14, 17 and 16 wrong answers within that budget, leaving 185, 139, 127 and 118 questions unfinished. Among completed answers the correct fractions were 88.7\%, 88.0\%, 86.8\% and 88.4\%, so most of the improvement in budgeted accuracy came from finishing more answers rather than from finishing them more accurately. At 32,768 tokens, natural correctness was 186, 190, 196 and 202, and final correctness including forced answers was 199, 196, 203 and 206. The reverse model finished 74 correct answers at 8,192 tokens, and 192 natural and 199 final correct answers at 32,768.

Relative to the parent, the all-layer transplant gained $+3.91$ points [$-0.39$, $+8.20$] in natural accuracy and $+1.56$ points [$-2.34$, $+5.47$] in final accuracy. Both point estimates are positive, and the natural-accuracy interval lies above $-2$ points, but the lower bound of the final-accuracy interval falls just below it. The registered criterion requires both, so on these 256 questions alone accuracy preservation within two points is not established, narrowly; the registered pooled test on 768 questions, which adds 512 new ones, establishes it (Section~\ref{sec:accuracy}). For the late-half transplant the differences were $+1.56$ [$-2.34$, $+5.86$] and $-1.17$ [$-5.86$, $+3.52$], and preservation is not established either. For the complete donor they were $+6.25$ [1.95, 10.55] and $+2.73$ [$-1.17$, $+7.03$], with both lower bounds above $-2$ on this panel. Compared directly with the donor, the all-layer transplant differed by $-2.34$ natural-accuracy points [$-6.64$, $+1.56$] and $-1.17$ final-accuracy points [$-5.08$, $+2.73$], and the late-half transplant by $-4.69$ [$-8.98$, $-0.39$] and $-3.91$ [$-8.20$, $+0.39$]. The reverse model's final count equals the parent's 199, against 206 for the donor and 203 for the all-layer transplant. Its difference from the donor, $-2.73$ final-accuracy points [$-7.03$, $+1.56$] and $-3.91$ natural-accuracy points [$-8.20$, $+0.39$], is unresolved, and like the forward transplant's differences it lies within sampling noise.

\paragraph{Where the accuracy differences sit.} The donor's final-accuracy advantage over the parent lies mostly in SuperGPQA, where it answered 38 of 64 questions correctly against the parent's 32; the late-half and all-layer transplants reached 32 and 34. Thirteen questions that both the parent and the donor solved were missed by the late-half transplant, while seven were solved by it alone; for the all-layer transplant the corresponding counts were five and eight. A registered retrospective split by the parent's thinking length in an earlier, independent run on the same questions shows a smaller saving on the longest quarter. On the 64 questions with the longest earlier parent traces within each source, the late-half transplant saved 17.16\% of sampled tokens [13.57, 20.78], against 23.89\% [19.39, 28.16] on the other 192; the donor saved 26.33\% [21.76, 30.81] and 32.31\% [28.36, 36.28]. The corresponding accuracy differences for the late-half transplant, $+1.56$ points [$-9.38$, $+12.50$] and $-2.08$ [$-6.77$, $+2.60$], are too imprecise to compare. Appendix~\ref{app:accuracy} examines the 37 final grades of the late-half transplant that changed relative to the parent.

\paragraph{Tokens per correct answer.} Across all questions the parent used 20,496 sampled tokens per correct final answer. The late-half transplant used 16,397, a saving of 20.00\% [13.69, 25.75], the all-layer transplant 15,083, a saving of 26.41\% [21.34, 31.24], and the donor 13,875, a saving of 32.31\% [27.17, 36.93]. On the 179 questions that both the parent and the late-half transplant answered correctly, the transplant generated 24.81\% fewer tokens [21.22, 28.49]; this outcome-selected subset accounts for 596,449 of its 864,957 saved tokens.

\paragraph{Wall time and board energy on one B200.} Native decoding and forced final answers took 3,544 seconds and 619.8 Wh of board energy for the parent, against 3,369 seconds and 559.5 Wh for the all-layer transplant. Its 24.93\% token reduction thus corresponded to 4.94\% less elapsed time and 9.73\% less gross board energy at this batch size of 16, because each batch finishes with its slowest answer: at least one answer reached the ceiling in 15 of 16 parent batches and 11 of 16 transplant batches, and the mean batch maximum fell only from 32,585 to 30,697 native tokens. The donor used 3,317 seconds and 545.1 Wh, the reverse model 3,499 seconds and 598.5 Wh, and the late-half transplant 3,611 seconds and 588.5 Wh. Each timing covers one run under the observed host load and excludes checkpoint loading and readouts, so these figures describe the observed runs rather than isolate a latency effect.

\subsection{The update moves the same questions in both directions, and not only at the ceiling}\label{sec:question_level}
The panel-level shares could arise from different questions in each direction. We therefore compared the four completed cells question by question, using sampled tokens and paired question-bootstrap intervals resampled within source.

\paragraph{The same questions move.} The questions the forward transplant shortened most are largely the ones the donor itself shortened most: the Spearman correlation between the forward saving and the donor's own saving per question was 0.60 [0.49, 0.70]. The questions that lengthened most when the parent MLPs were restored inside the donor are again the ones the donor had shortened most, 0.65 [0.56, 0.72]. The forward saving and the reverse cost correlate at 0.34 [0.22, 0.45] and share a sign on 72\% of questions. Each correlation pairs differences that share one model's trace, so sampling noise can inflate as well as attenuate it; we treat these exploratory correlations as descriptive.

\paragraph{The saving is not a truncation artifact.} Thirty-five parent traces reached the 32,768-token ceiling, against 22 for the forward transplant, 24 for the reverse hybrid and 16 for the donor. Questions on which the parent hit the ceiling contribute 14.6\% [6.8, 22.8] of the forward saving and 15.3\% [8.5, 22.4] of the donor's. On the 220 questions where both the parent and the forward transplant finished naturally, the transplant saved 3,977 tokens per question, the same as its 3,972 across all 256. On the 216 questions where both the donor and the reverse hybrid finished naturally, restoring the parent MLPs added 3,614 tokens per question, against 3,651 overall.

\paragraph{The transplant reproduces the donor's profile across problem length.} Grouping questions by the parent's own length gives an inverted U for both models (Table~\ref{tab:quartiles}). The relative saving rises from the shortest quarter to the third and falls in the longest, where the parent averaged 30,745 tokens and most often needed its long reasoning. In every quarter the forward transplant recovered between 74\% and 91\% of the donor's saving. By source, the donor saved least on hard competition mathematics (19.2\% of the parent's tokens, against 34.9--39.6\% elsewhere), consistent with long reasoning paying there \citep{lorup26}, and the forward transplant recovered 81.1\% of that smaller saving. These per-quarter and per-source shares each rest on 64 questions and are descriptive.

\begin{table}[ht]
\centering\small
\caption{Saving by quarter of the parent's own sampled length on the 256-question panel. Saving is the share of the parent's tokens removed; the last two columns give the forward transplant's saving and the reverse hybrid's added length as shares of the donor's saving in the same quarter. Sixty-four questions per quarter.}\label{tab:quartiles}
\begin{tabular}{rrrrr}
\toprule
Parent mean tokens & Donor saving & All-32 transplant saving & Forward share of donor & Reverse share of donor\\
\midrule
4,499 & 25.5\% & 19.9\% & 78.1\% & 97.0\%\\
10,015 & 33.2\% & 29.3\% & 88.2\% & 107.3\%\\
18,469 & 40.3\% & 36.6\% & 90.7\% & 67.3\%\\
30,745 & 23.2\% & 17.2\% & 74.2\% & 68.8\%\\
\bottomrule
\end{tabular}
\end{table}

\section{Alternative scoring and blinded review leave the late-transplant accuracy estimate unchanged}\label{app:accuracy}
This appendix examines the 37 final grades of the late-half transplant that changed relative to the parent on the 256-question panel. An alternative scorer retained all 17 transplant gains and 19 of the 20 losses. Only one lost item lacked a parsed hybrid answer. Twelve losses occurred after both models had finished naturally, and the transplant generated fewer tokens on 11 of the 20 losses. The alternative final counts were 199 for the hybrid and 201 for the parent ($-0.78$ points [$-5.47$, $+3.91$]). Two further language-model reviewers independently judged the committed answers on all 37 originally discordant items, with checkpoint identities and grades concealed. They agreed on both grades on 36 of 37 items. One found 16 gains and 16 losses, the other 16 gains and 15 losses. Both credited several previously discordant answers on both sides. This selected review gives no estimate of errors shared by both checkpoints on the 219 originally concordant questions. All main estimates retain the original scoring rule.

\section{The limits rest on accuracy precision, a one-way dial and an open placement test}\label{app:limits}
\paragraph{Accuracy precision.} Under paired binary scoring, precision depends on the fraction of questions on which two models differ: at 10\% discordance and zero net difference, the approximate 95\% half-width is 3.9 percentage points for 256 questions, 2.7 for 512 and 2.2 for the 768 questions of the pooled test, which the all-layer transplant cleared. A precisely measured reduction in length can coexist with uncertainty about a two-point accuracy margin. The late-half transplant was not part of the pooled test, and its 256-question interval [$-5.86$, $+3.52$] includes larger losses. Against the donor, the late-half transplant finished 4.69 points [0.39, 8.98] fewer naturally correct answers. Whether a shorter trajectory keeps useful verification therefore remains a question about accuracy rather than length.

\paragraph{What the MLP update does not account for.} The part of the saving that the MLP update does not account for, 16.69\% in the forward direction and 23.41\% in the reverse direction in point estimate, lies in the non-MLP weights or in their interactions with the MLPs; the two intervals overlap widely, and the gap between them should not be read as a further effect.

\paragraph{The signed dial.} Scaling the stored MLP update gives a signed family of edits, read against the projection each realizes in BF16 (Appendix~\ref{sec:update}). At a true 8,192-token ceiling on the 256 questions, the full edit ($\alpha=1$) used 8.81\% fewer sampled tokens than the parent and finished 107 naturally correct answers against 71, with 178 final correct answers against 177. Doubling it ($\alpha=2$) saved 12.78\% and finished 114 naturally correct answers, with 175 final correct answers; its accuracy interval reaches $-5.47$ points, so at this budget the stronger edit fails the two-point criterion. Subtracting the update ($\alpha=-1$) did not lengthen reasoning at this cap: it used 60 fewer sampled tokens per question, with an interval spanning both directions, finished 72 naturally correct answers, and lowered final correct answers from 177 to 163, $-5.47$ points [$-10.16$, $-1.17$]. Whether a negative edit spends extra tokens usefully where long reasoning pays is tested separately, on 64 competition-mathematics questions with an uninterrupted 65,536-token budget. At 8,192 tokens that comparison is censored: 63 parent traces and all 64 negative-edit traces reached the ceiling, with 1 and 0 naturally correct answers and 21 and 18 with forced final answers. The intermediate strengths are still being measured.

\paragraph{Recipients.} In Qwick-3.5-9B the 96 MLP matrices equal the parent's before the patch. On 128 Japanese questions from JMMLU \citep{yin24jmmlu} the patch cut thinking tokens by 15.3\% [1.9, 26.9], but total generated tokens fell by 12.4\% with an interval that includes zero, because the patched model more often explained its answer after thinking. Correct answers in the requested format fell from 86 to 69 while accuracy by the committed letter was 109 against Qwick's 108 ($+0.8$ points [$-3.9$, $+5.5$]). Two independently learned brevity edits therefore stack on thinking length, at a cost to output format. In Qwen3.5-9B-Neo, a community fine-tune of the same parent on reasoning-distillation and competitive-programming data \citep{jackrong26neo}, at 8,192 tokens on the 256 questions, the patch raised generated tokens by 1.31\%, with an interval allowing a small saving or increase.

\paragraph{Placement controls.} The 18-layer control takes nine whole trained MLP layers from each half, and its squared update matches the late half's to within $10^{-7}$. A finer control selects trained MLP weights across all 32 layers that match the late-half edit exactly in both the number of addressed weights (2,415,919,104) and the number of changed weights (923,758,022), with a squared update within 0.02 parts per million of it; an earlier version of this mask changed 17.6 million more weights than the late edit and was replaced. Its behavioral test is queued.

\paragraph{Fixed prefixes and free generation answer different questions.} Next-token distributions can agree closely at a shared prefix and diverge after a single different token, and a few columns can reproduce a local activation with little effect on the rest of the network. A compact intervention therefore earns a behavioral interpretation only from paired measurements of naturally completed answers, final answers and sampled tokens.

\begin{figure}[t]
\centering\includegraphics[width=.96\linewidth]{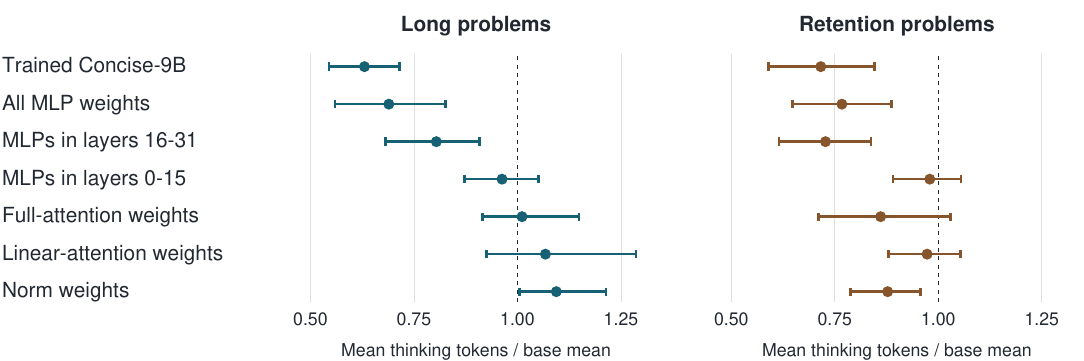}
\caption{Mean thinking-token ratios for the trained model and transfers into the parent. Dots are ratios of capped panel means. Lines show exploratory 95\% paired question-bootstrap intervals. A ratio of one corresponds to the unchanged parent. The two panels have different generation ceilings.}\label{fig:transfer}
\end{figure}

\section{Development panels: the MLPs, not attention or normalization, carry the shortening}\label{sec:localization}
\paragraph{Which component transfers brevity?} Across the 16 long questions, swapping all MLP weights into the parent recovered 84\% of the observed base-to-Concise decrease in mean thinking length. The full-attention and linear-attention transplants had respective ratios of 1.01 and 1.07. At the shorter cap, the normalization transplant produced a ratio of 0.88, while on the long panel it produced 1.09 (Figure~\ref{fig:transfer}). A shorter trace in one setting can therefore be a poor guide to which subsystem to edit in another setting.

\paragraph{Dependence on the recipient.} The same MLP changes shortened generation on both backgrounds. Relative to the parent, $H_{\rm MLP}$ used 6,846 fewer thinking tokens per long question [95\% interval 3,554 to 10,249]. Comparing $C$ to $R_{\rm MLP}$ gave 6,115 fewer tokens [3,767 to 8,475]. The interaction, measured as the difference between these two signed effects, was $+731$ tokens [$-2{,}774$ to $+4{,}404$]. On retention the corresponding interaction was $-128$ [$-1{,}305$ to $+940$]. These four checkpoints give direct estimates on two complementary backgrounds. The interaction intervals permit substantial departures from additivity.

\begin{table}[tb]
\centering\small
\caption{Capped mean thinking tokens and correct answers on the long and retention panels. Natural requires a completed answer without a forced readout. Final includes the registered readout for unfinished outputs. Counts use all 16 or 18 questions.}\label{tab:results}
\begin{tabular}{@{}lrrr@{\hspace{1.1em}}rrr@{}}\toprule
&\multicolumn{3}{c}{Long ($n=16$)} & \multicolumn{3}{c}{Retention ($n=18$)}\\
\cmidrule(lr){2-4}\cmidrule(l){5-7}
Checkpoint & Thinking & Natural & Final & Thinking & Natural & Final\\\midrule
Qwen3.5-9B & 22,039&8&10&6,698&8&14\\
Concise-9B & 13,897&11&11&4,797&12&15\\
Parent + all trained MLPs &15,193&8&8&5,139&11&13\\
Parent + MLPs 0--15 &21,218&9&12&6,561&7&13\\
Parent + MLPs 16--30 &20,426&10&10&5,476&10&14\\
Parent + MLP 31 &23,650&9&9&6,132&10&14\\
Parent + MLPs 16--31 &17,721&9&11&4,873&11&14\\
Concise + all parent MLPs &20,012&12&12&6,484&10&14\\\bottomrule
\end{tabular}
\end{table}

\paragraph{Depth.} The late-half transplant used 3,498 fewer thinking tokens per long question than the early-half transplant [1,318 to 5,784] and 1,687 fewer per retention question [920 to 2,536]. Compared directly with the unchanged parent, the late-half transplant shortened 11 of 16 long responses and lengthened one, with four ties. On retention it shortened 13 of 18 and lengthened two, with three ties. Even the late-half result corresponds to more than two billion selected entries. The early--late contrast was calculated after inspecting the existing outcomes. It supplies a direct paired estimate of the observed difference between the halves, which differ in update size as well as depth: the late half holds 57.0\% of the squared MLP update (Section~\ref{sec:update}).

\begin{figure}[tb]
\centering\includegraphics[width=.90\linewidth]{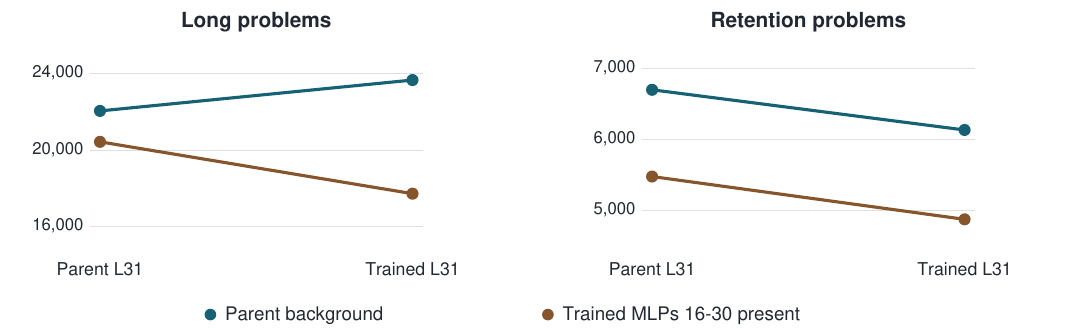}
\caption{Mean thinking tokens before and after adding the trained MLP in the final layer (L31). Each line uses the same questions and paired seeds at its two endpoints. The brown lines already include the trained MLPs from layers 16--30 at both endpoints. Axes use separate token ranges across panels. The differences between slopes and their paired uncertainty are reported in the text.}\label{fig:partition}
\end{figure}

\paragraph{Does layer 31 carry the late-half effect?} To locate the shortening more precisely, we divide the late-half MLP transplant into two disjoint factors, the final layer and the preceding 15 layers. On the long panel, layer 31 alone increased mean thinking by 1,611 tokens per question [95\% interval $-1{,}103$ to $+5{,}160$]. Adding this same layer to the trained MLPs in layers 16--30 shortened responses by 2,705 tokens [$-5{,}619$ to $-254$ for the signed change]. The change in the layer-31 effect between backgrounds was $-4{,}316$ [$-10{,}192$ to $+158$]. On retention, the two marginal changes were $-566$ and $-603$ tokens, with an interaction of $-37$ [$-941$ to $+850$]. Layer 31 alone fails to recapitulate the long-panel shortening. Confirming the contrasting slopes would require questions held out from this localization study, and sampling variation in these few long traces also fits the observations (Figure~\ref{fig:partition}).

\paragraph{What happens to answer quality?} Table~\ref{tab:results} presents both accuracy endpoints. With the entire MLP transfer, naturally correct long answers remained at 8/16, but final correct answers fell from 10/16 to 8/16. Restoring the parent MLPs in the trained model lengthened reasoning and increased naturally correct long answers from 11 to 12, while naturally correct retention answers fell from 12 to 10. For the late-half transplant, natural correctness increased from 8/16 to 9/16 on long questions (two gains, one loss) and from 8/18 to 11/18 on retention (three gains, no losses). The corresponding exploratory 95\% intervals on the long-question accuracy change span $-12.5$ to $+25.0$ percentage points for natural correctness and $-18.75$ to $+31.25$ for final correctness. These counts are insufficient to certify accuracy preservation.

\paragraph{Where are the saved tokens?} The measured interval after answer stability shortened by 3,094 tokens per long question and 1,744 per retention question (Table~\ref{tab:readouts}). These represent 71.6\% and 95.6\% of mean total savings, respectively. The 95\% intervals on those fractions were [23.6\%,124.5\%] and [34.3\%,140.9\%]. Fractions above 100\% arise when estimated shortening after the fixed point exceeds total shortening. The same four long questions reached the generation ceiling in both arms. They contributed zero net thinking-token savings and a mean shift of 2,048 tokens from after to before the fixed point. Among the 12 questions finished naturally by both arms, the post-stability interval accounted for 3,442 of 5,758 saved tokens per question. On retention, four of eight parent truncations finished naturally after the transplant, while every naturally finished parent question still finished naturally.

\begin{table}[tb]
\centering\small
\caption{Retrospective answer stability under forced prefix readouts. Entries are mean thinking tokens per question. Savings equal parent minus transplant, with paired 95\% intervals in brackets. Both panels are exploratory.}\label{tab:readouts}
\begin{tabular}{@{}lrrr@{}}\toprule
& Parent & MLPs 16--31 & Tokens saved [95\% interval]\\\midrule
\multicolumn{4}{@{}l}{\textit{Long questions, 16 paired traces}}\\
Before stable readout &10,222&8,998&1,224 [$-$824, 3,328]\\
After stable readout &11,817&8,723&3,094 [780, 5,478]\\
Total thinking &22,039&17,721&4,318 [2,157, 6,418]\\[2pt]
\multicolumn{4}{@{}l}{\textit{Retention questions, 18 paired traces}}\\
Before stable readout &2,551&2,470&81 [$-$673, 988]\\
After stable readout &4,147&2,403&1,744 [461, 2,852]\\
Total thinking &6,698&4,873&1,825 [1,075, 2,607]\\\bottomrule
\end{tabular}
\end{table}

\paragraph{Do the shorter traces follow the same words?} We compared raw thinking-token IDs from the first generated position until the first mismatch. Replaying the unchanged parent reproduced its entire thinking sequence on every development question. With the late-MLP transplant, all 16 long traces and all 18 retention traces contained a lexical mismatch before either thinking sequence ended. The two models shared a median of 18 starting tokens on long problems and 9.5 on retention. Thus every shorter trajectory had already diverged before its closing token. A change to punctuation can end a shared prefix, so this comparison does not by itself establish a different reasoning strategy.
\paragraph{A small edit with the opposite point estimate.} In an earlier screen, we approximated the trained-minus-parent update to the layer-31 MLP down projection by its leading singular component and added the resulting rank-one update to the parent. On a 64-question, 8K-token screen it reduced mean thinking length by 5.5\%. On the 16-question long panel its ratio was 1.119 [0.995 to 1.305] relative to that experiment's baseline. A perturbation matched for realized update norm produced a target-to-random ratio of 1.101 [0.966 to 1.289] on the long panel. This earlier serving configuration reproduced 6/16 parent sequences on exact replay. Its estimates use its own contemporaneous controls. Under the later serving configuration, transplanting the complete final-layer MLP also gave a positive point estimate on the same long questions.

\section{The removed thinking is mostly slack after the answer has stabilized}\label{sec:slack}
Concise self-training was meant to remove slack, the thinking that continues after the answer is already fixed; in the original evaluation 86\% [83, 90] of the thinking tokens it saved came after that point \citep{lorup26}. We asked whether the transplants remove the same part of a trace. On the 64 questions designated for forced readouts, the parent generated 17,208 thinking tokens on average, 9,258 of them after its eventual answer first stabilized on the readout grid. After stabilization, the all-layer transplant saved 3,195 tokens per question [1,432, 4,891], the late-half transplant 3,624 [2,065, 5,187] and Concise-9B 3,837 [2,043, 5,552]. Before stabilization the savings were $+798$ [$-716$, $+2{,}487$], $-271$ [$-1{,}819$, $+1{,}327$] and $+1{,}080$ [$-553$, $+2{,}776$], all compatible with zero. Under the registered readout analysis, the post-stability interval accounts for 80\% [39, 121] of the all-layer transplant's thinking saving on this subset, 108\% [63, 160] of the late-half transplant's and 78\% [44, 112] of the donor's; a share above 100\% means the interval before stabilization grew. These estimates include incorrect answers and traces too short to admit an interior readout. On the questions that both the parent and the transplant answered correctly, the post-stability saving was 4,546 tokens for the all-layer transplant (48 questions) and 3,544 for the late-half transplant (45 questions).

\paragraph{Deep in the trace.} A registered analysis of the late-half transplant on all 256 questions splits each trace's thinking into position bands. Of the 3,459 thinking tokens it saved per question, 167 [113, 222] fell within the first 4,096 positions, 587 [433, 745] between 4,096 and 8,192, 1,210 [928, 1,505] between 8,192 and 16,384, and 1,495 [1,109, 1,910] beyond 16,384. The saving therefore grows with depth into the trace.

\paragraph{Not verbatim looping.} Across all 256 questions, the late-half transplant had 53.0 fewer positions per trace that repeated a previous exact 32-token span. These account for 1.53\% [0.82, 2.61] of the 3,459 mean thinking tokens it saved. The measure misses repetition expressed in different words, but verbatim loops are rare in this parent (Appendix~\ref{app:verbatim}), unlike the smaller model that motivated earlier direct edits \citep{takehi26}.

\paragraph{Not only a different opening.} Concise-9B begins traces with \emph{Here} more often than its parent, so a shorter trace could reflect a different opening rather than less slack. In the original 64K-budget development data, 721 paired draws on 347 questions began with the same first 32 re-tokenized response tokens, and Concise-9B still generated 4,756 fewer tokens [4,108, 5,453]. At 64 shared tokens the difference was 4,444 [3,163, 5,933] over 116 pairs. This observational comparison conditions on the models' sampled openings. Appendix~\ref{app:history} reports source coverage, tokenizer checks and the difference between the 498-question development and 8,983-question held-out estimates.

\paragraph{Marker definitions and counts.} Section~\ref{sec:reopening} summarizes the marker analysis. Thinking tokens were decoded with the parent's tokenizer, token by token and without skipping special tokens, and each match was mapped back to its token position. Reconsideration markers match \emph{Wait}, \emph{wait}, \emph{Hmm}, \emph{Hold on}, \emph{Alternatively}, \emph{On second thought}, \emph{reconsider}, \emph{Let me rethink} and \emph{Let me reread}, as whole words. Verification markers match, ignoring case, \emph{double-check} or \emph{double check}; \emph{Let me} followed by \emph{verify}, \emph{check}, \emph{confirm}, \emph{recheck}, \emph{re-examine}, \emph{reverify}, \emph{recalculate}, \emph{recompute}, \emph{reevaluate} or \emph{redo}, with or without a hyphen after \emph{re}; \emph{recheck}; \emph{sanity check}; and the word \emph{verify}. The registered replication on the 512 new questions used the same patterns and the same stabilization rule. Table~\ref{tab:markers} gives the per-cell results on the 256-question panel. The all-layer transplant used 1.54 reconsideration markers per thousand thinking tokens after stabilization, against 2.36 for the parent. In the first 2,048 thinking tokens its rate was 1.51 against the parent's 1.68 per thousand, a difference of $-0.17$ [$-0.27$, $-0.07$].

\begin{table}[ht]
\centering\small
\caption{Reconsideration and verification markers in the thinking of the four cells on the 256-question panel. Per-trace means with 95\% paired question-bootstrap intervals resampled within source; rates are markers per 1,000 thinking tokens. The post-stabilization column uses the 64 questions with forced readouts.}\label{tab:markers}
\begin{tabular}{lrrrrr}
\toprule
& \multicolumn{3}{c}{Reconsideration} & \multicolumn{2}{c}{Verification}\\
\cmidrule(lr){2-4}\cmidrule(lr){5-6}
Cell & Per trace & Per 1K & After stabilization & Per trace & Per 1K\\
\midrule
Parent & 34.9 [31.4, 38.4] & 2.30 & 21.8 & 7.5 & 0.49\\
All-32 MLP transplant & 19.4 [17.1, 21.6] & 1.74 & 9.3 & 5.4 & 0.48\\
Reverse hybrid & 30.7 [27.6, 33.8] & 2.19 & 17.1 & 7.1 & 0.50\\
Concise-9B & 16.8 [14.9, 18.8] & 1.64 & 7.9 & 4.8 & 0.47\\
\bottomrule
\end{tabular}
\end{table}

\section{Matched-prefix tests find no closing-token-specific signal}\label{app:prefix}
\paragraph{Where does a trained stop signal enter the computation?}
The vocabulary readout has shape $248{,}320\times4{,}096$. Its BF16 payload is byte-identical between the parent and the fine-tuned model. For an identical input prefix and readout $W$, differences in $Wh$ between the models therefore originate upstream of the readout.
We tested the effect of the broad late-MLP transplant at 48 held-out prefixes from 24 matched pairs. Each pair contains a still-working and an answer-stable question matched for task area and native thinking-token position. Both source traces eventually finish naturally with a correct answer. We queried the served models at four positions within the last 25 tokens of each prefix. The unit of replication was the question pair. Raw log probability of the closing token fell by 0.98 nats in the answer-stable condition and 1.62 in the still-working condition. The resulting contrast of $+0.64$ nats (95\% paired interval $[+0.22,+1.07]$) also appeared for end-of-turn and newline tokens. Subtracting the end-of-turn contrast gave $+0.04$ $[-0.08,+0.16]$. Subtracting the newline contrast gave $-0.09$ $[-0.36,+0.17]$. At these interior positions the data give little support to a closing-token-specific interaction. Figure~\ref{fig:boundaries} adds two fixed-prefix diagnostics: the directional write that motivated the activation edit, and the parent's probability of sampling the closing token at a sentence boundary.

\paragraph{Writing a teacher's scalar decision into one row.}
If only the output row for closing token $c$ changes by $d$, its full-softmax log odds shift exactly by $h^\top d$ for a fixed hidden state $h$. To test the representation available to a static edit, we estimated a vector $d$ to approximate the native teacher-minus-parent change in closing-token log odds on the same prefixes. A closed-form ridge regression used four time points per question from 24 fit pairs. Six-fold validation kept each pair together when selecting regularization. We baked the resulting 4,096-vector into the BF16 parent head before analyzing the 24 separate test pairs. Using saved parent hidden states, the rounded row predicted the held-out teacher change with correlation 0.729 across 192 positions and mean squared error 2.36, compared with 4.93 for a fit-set constant. A norm-matched randomly oriented row gave error 8.33. Nearby positions share a trajectory, so the 192 observations do not represent 192 independently sampled questions. The held-out target changes were negative in both conditions. This prediction concerns a low-probability token at interior positions. Actual shortening and preservation of answers require comparison of generated trajectories.

\paragraph{Can a linear readout identify a stabilized answer?} We used 96 naturally correct, independent development trajectories to compare working prefixes with prefixes after the correct answer had stabilized, matching each working example to a different question from the same source at the same native reasoning-token position. The first 24 pairs fitted a regularized linear readout on the parent residual stream, averaged over the last 36 prefix positions; a further 24 disjoint pairs tested whether the readout assigned the higher score to the stabilized prefix. The prespecified layer was 23 (zero-indexed), and a second analysis chose the layer by leave-one-pair-out concordance within the fitting set. The layer-23 readout ordered 13 of 24 test pairs correctly (54.2\%, paired-bootstrap interval 33.3--75.0\%), with an unpaired AUROC of 0.491 [0.351, 0.641]; the fit-selected layer, 6, ordered 12 of 24. On the same layer-23 axis, the all-layer MLP transplant shifted both conditions in the positive direction, and its additional shift on stabilized examples was 0.0049 fit-score standard deviations [$-0.0032$, $+0.0129$]. The next-token log probability of \texttt{</think>} fell by 1.64 nats [1.02, 2.27] on stabilized examples and by 2.04 [1.34, 2.72] on working examples, a stable-minus-working difference of $+0.41$ nats [$-0.42$, $+1.22$]. With 24 test pairs the interval cannot exclude a moderately strong signal, so the test detects no linear readout of stabilization rather than showing that none exists. These measurements concern specific interior positions of parent trajectories, which are off-policy for the transplant. The immediate change in closing probability at those positions points in the opposite direction to the shorter native generations (Section~\ref{sec:slack_stop}).

\begin{figure}[tb]
\centering\includegraphics[width=.94\linewidth]{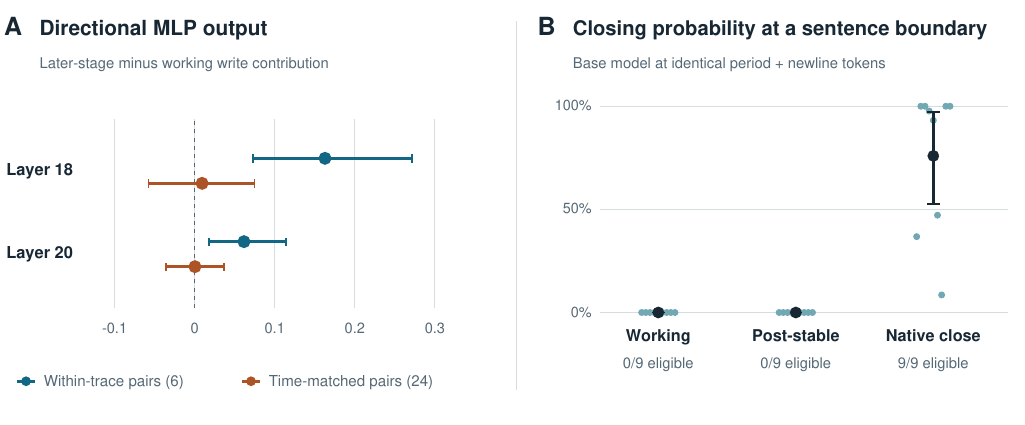}
\input{mechanism/mechanistic_boundaries_caption}
\end{figure}

\section{The trained MLPs carry most of the donor's next-token change}\label{sec:kl}
When parent and donor see the same prefix, how much of their difference in next-token predictions travels with the trained MLP weights? Let $p_C$, $p_B$ and $p_H$ be the full-vocabulary distributions of the donor, parent and hybrid at a fixed position. We measure the fraction of the donor-to-parent divergence removed by the hybrid,
\[
  1-\frac{\sum D_{\rm KL}(p_C\,\|\,p_H)}{\sum D_{\rm KL}(p_C\,\|\,p_B)}.
\]
The sums equally weight positions within each question and questions within the panel. The comparison uses raw distributions before decoding filters, under the same forward implementation for each checkpoint. The vocabulary output weights are byte-identical in all arms.

\paragraph{Deep in a reasoning trace.} On 48 held-out parent traces, we fixed prefixes 2,048--12,288 thinking tokens into generation (median 5,120). A matched pair contains one working trace and one answer-stable trace at similar depth. We evaluated four positions in the last 25 tokens of each prefix, keeping all four inside the question when resampling the 24 pairs. Mean donor-to-parent divergence was 0.07128 nats. Transplanting all 32 MLPs reduced it to 0.00656 nats, removing 90.80\% [95\% interval 89.07, 92.12]. Transplanting only layers 16--31 reduced it to 0.01983 nats, removing 72.19\% [66.82, 76.77]. The full transplant removed 90.71\% on working and 90.91\% on stable prefixes. Recomputing the donor's closing-token log probability from saved hidden states differed from its forward capture by 0.018 nats on one check question. Omitting that trace gave 90.57\% and 71.62\% for the two transplants.

\begin{figure}[tb]
\centering\includegraphics[width=.96\linewidth]{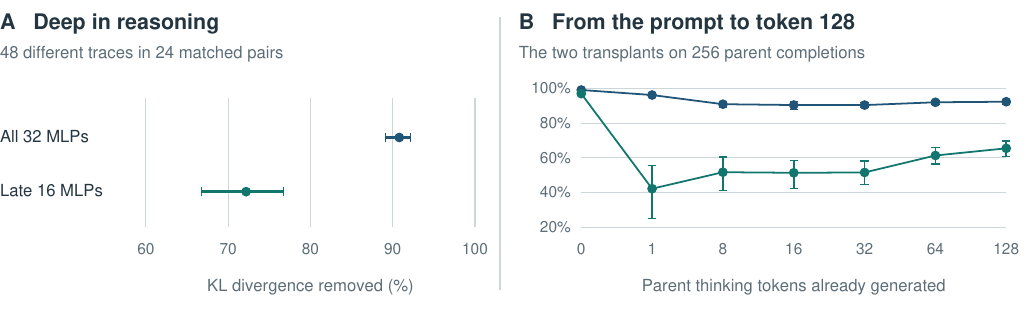}
\caption{Fraction of donor-to-parent next-token divergence removed at fixed parent prefixes. Left, two MLP transplants deep into 48 traces. Right, full- and late-MLP transplants at seven offsets on 256 questions, before any token at offset zero. The panels sample different questions and positions. Lines on the left and vertical bars on the right give 95\% paired bootstrap intervals. Horizontal spacing on the right denotes sampled offsets.}\label{fig:donorkl}
\end{figure}

\paragraph{At the beginning of generation.} On all 256 questions from the edit-evaluation panel, a separate CPU forward pass used the parent's actual first 128 thinking tokens. We evaluated the prompt alone and six subsequent offsets. All 1,792 question--offset combinations were present. Mean donor-to-parent divergence was 0.16076 nats. With the trained MLPs in all 32 layers the mean fell to 0.00502, a reduction of 96.88\% [96.55, 97.17] under question resampling within source. The late-half transplant removed 83.91\% [82.37, 85.38]. The prompt-only position accounted for 66.52\% of the total donor-to-parent divergence. At that position, the full and late transplants removed 99.28\% and 97.17\%, respectively. Omitting the prompt in a descriptive sensitivity analysis gave 92.10\% [91.43, 92.72] for all MLPs and 57.58\% [54.53, 60.47] for late MLPs across the remaining six positions (Figure~\ref{fig:donorkl}). Coarsening the vocabulary into thinking-close, end-of-text and other tokens retained only $8.15\!\times\!10^{-7}$ of donor-to-parent divergence. Nearly all the early change therefore concerned the relative probabilities of continuing tokens. The reciprocal transplant gives the same answer from the donor's side. Restoring the parent MLPs in all 32 layers of Concise-9B removed only 20.88\% [19.69, 22.14] of the divergence (mean 0.12720 nats), so the parent MLPs alone put back 79\% of the parent's early next-token behavior, in line with the 77\% of the token saving that the same reverse transplant undoes in generation (Section~\ref{sec:transfer}). Matching a next-token distribution at shared prefixes leaves free-running length and accuracy to be measured separately.

\paragraph{Which MLP projection transfers the change?} We tested every combination of trained gate, up and down matrices throughout all 32 layers on the same two sets of fixed prefixes. Table~\ref{tab:projections} gives the fraction of next-token divergence removed in this independent GPU forward pass. Down projections alone recovered the largest fraction on both panels, and their advantage over gate and up was greater deep into a trace. Pairs of families overlapped near the start of generation: each pairwise interaction there was about $-13$ to $-14$ points, for example $-13.20$ [$-15.19$, $-11.33$] for up and down. Deep in a trace the pairs combined roughly additively, so adding up to down raised recovery from 56.34\% to 80.92\%, with an interaction of $-2.92$ [$-8.16$, $+3.34$]. Gate with down removed more than 70\% on both panels. No single family met the criterion prespecified for the early panel (at least 70\% removed, with a lower 95\% bound above 60\%), and none reached 70\% deep in a trace.
\begin{table}[tb]\centering\small
\caption{Percentage of donor-to-parent KL divergence removed by transplanting trained MLP projections, across all 32 layers. Early covers seven offsets on 256 questions and deep covers four positions on 48 traces. Each column transplants the named projection families in every layer; full uses gate, up and down together.}\label{tab:projections}
\begin{tabular}{@{}lrrrrrrr@{}}\toprule Prefixes & Gate & Up & Down & Gate + up & Gate + down & Up + down & Full\\\midrule
Early & 44.87 & 44.00 & 52.52 & 75.28 & 83.30 & 83.32 & 96.83\\
Deep & 17.11 & 27.49 & 56.34 & 46.37 & 74.96 & 80.92 & 90.78\\\bottomrule\end{tabular}
\end{table}

\section{A compact activation edit does not shorten generation}\label{sec:independent}
Can the change be written as a small program instead of a transplant? An intervention derived from four development problems changed 64 columns in each of two parent MLP down projections, 518,958 stored weights (Appendix~\ref{app:construction}). A random control used the same columns with matched update norm. Both interventions were fixed before evaluation. On all 256 questions, thinking-token means were 15,310 for the targeted edit, 15,526 for the random direction and 15,181 for the parent (Table~\ref{tab:independent}). The targeted-to-parent ratio was 1.0085 [0.9760, 1.0420], which excludes a 5\% reduction on this panel; the edit recovered $-2.8\%$ [$-14.1$, $+7.2$] of the donor's sampled-token saving, against 70.87\% for the late-half transplant. The targeted-to-random ratio was 0.9860 [0.9509, 1.0225].

Relative to the parent, natural accuracy changed by $+0.39$ percentage points [$-3.52$, $+4.30$] and final accuracy by $+1.17$ points [$-2.73$, $+5.08$]. Relative to the matched control, the corresponding differences were $+2.34$ [$-1.95$, $+6.64$] and $-0.78$ [$-4.69$, $+3.13$]. All 768 generations entered the three-arm comparison. The estimated post-stability saving on the fixed 64-question subset was $-28$ tokens [$-1{,}367$, $+1{,}393$].

\section{Development screens: neither compact edit shortened the long traces}
We specified two compact edits and a matched control for each before independent generation. The original development panels also measure whether the edits recover the effects that motivated them.
The activation-informed rule uses four paired working and late-checking trace prefixes to choose two late MLPs and 64 output columns per layer. It reflects and amplifies the component of these columns along a direction derived from the parent activations, while a control uses an orthogonal random direction on the same columns. The donor-informed rule copies coherent gate, up and down parameters for the top $1/16$ of late-MLP neurons ranked by their normalized trained-minus-parent update energy. Its control uses the same support and randomized signs (Appendix~\ref{app:construction}).
\paragraph{Behavior on the development panels.} The activation-informed rule changed 518,958 stored BF16 entries in the parent, about 0.0058\% of text-model parameters. On long questions, it used 22,026 mean thinking tokens, compared with 22,039 for the parent and 22,112 for the random-direction edit. On retention, the corresponding means were 6,001, 6,698 and 6,690. Final correctness on retention was 13/18, 14/18 and 14/18, respectively. Natural correctness was 10/18, 8/18 and 9/18. The targeted-to-random thinking ratios were 0.996 [0.881, 1.114] on long questions and 0.897 [0.825, 0.963] on retention. On retention, the targeted edit gained one naturally correct answer relative to its random control; for final correctness it gained one answer and lost two (13 against 14 correct). The donor-informed neuron selection lengthened the long traces to 24,602 mean tokens, compared with 24,119 under its sign control and 22,039 for the parent. A separate decoding control that added two nats to the closing token's logit used 22,025 tokens on long problems and 6,616 on retention. We carried the frozen activation edit forward under the independently registered evaluation regardless of these development outcomes.

\label{app:screens}
\section{Sparse writes reproduce the local MLP response only as a shared shift}\label{sec:sparse}
A failed sparse behavioral edit leaves open whether donor weights reveal a better write. We asked a narrower question with a numerical answer: can a small set of columns reproduce the trained change to an MLP's output on the same parent input? We measured recovery as $1-\mathrm{SSE}/\sum\|y\|^2$, with $y$ the donor-minus-parent local output and a zero-change baseline. A constant predictor can score well when the response is similar across questions, so we report each write against a constant fitted to the same target. In the following experiments, fitting used 48 questions and evaluation used 48 disjoint questions, and we retained matched question pairs when estimating uncertainty.

\paragraph{Copying learned columns or constructing new values.} Across all 32 down projections, selecting 64 genuine donor columns per layer by their fit-set effect recovered 25.2\% of the down-only change on 24-token window means. Random columns recovered 0.9\%. Recovery with genuine values rose to 51.1\% at 256 columns and 97.1\% at 2,048. We then selected 16 parent input features per late layer with stable nonzero means. Fitting a write on these columns and baking it into BF16 weights recovered 98.01\% on held-out window means, compared with 5.69\% for copying the genuine trained values on precisely those columns. A constant fit-set mean per layer recovered 98.17\%, and the write did not exceed it: the paired difference was $-0.16$ points [$-0.40$, $+0.09$]. On 60 further questions, the constructed and genuine same-column changes recovered 97.34\% and 5.35\%, and the write fell 0.73 points [0.31, 1.21] below the constant. The chosen columns provide a place to write a shared output, while most of the original change is produced elsewhere (Appendix~\ref{app:local}).

\paragraph{Individual tokens and the complete MLP.} At four unaveraged positions per check question the same late-layer edit recovered 91.15\% when only the donor down projection defined the target. Replacing gate, up and down together in the target reduced this to 63.42\% [62.47, 64.46] under BF16 evaluation. A constant fitted to the down-only target scored 63.82\% on this joint target, so the write again matched a constant (paired difference $-0.40$ points [$-0.98$, $+0.18$]). Even applying the entire genuine donor down projection recovered only 70.28\% of the joint change. A constant fitted to the joint target itself recovered 77.85\% on individual positions and 91.52\% on their four-position mean in layers 16--31. Time averaging therefore changes the difficulty of the reconstruction problem.

\paragraph{A joint program in all 32 layers.} A second program fitted 64 parent down-projection columns per layer in all 32 layers directly to the joint gate/up/down output difference. In a separate forward pass over all 32 layers, it recovered 83.00\% [81.57, 84.33] on individual tokens, against 77.80\% for the joint-target fit mean. The last 16 layers contributed 99.90\% of the target's squared magnitude. Weighting layers equally instead gave 32.21\% for the program and 45.30\% for the mean. A registered variant asked whether one fixed sparse write per layer could produce the donor's change on answer-stable prefixes while leaving still-working prefixes unchanged. On 24 held-out pairs, its conditional recovery was 14.4\% [7.1, 21.6], no better than the 15.7\% [9.8, 21.5] of the same fit with shuffled condition labels. These are localized reconstructions of a donor response concentrated in late layers.

\paragraph{Does the sparse write survive the rest of the network?} We propagated the fitted 64-column program, which changes 8,184,586 stored BF16 entries (0.0914\% of parameters), through all 32 layers at fixed parent prefixes. At the six positions after the prompt on all 256 questions, it removed 32.01\% [29.23, 34.56] of the donor-to-parent next-token divergence, against 1.06\% [0.21, 1.88] for a matched rotation; including the prompt position, it removed 20.91\% [19.34, 22.48]. On 48 questions disjoint from fitting and dose selection, recovery at these positions was 35.77\% [30.37, 40.49] at the fitted strength and 52.36\% [41.74, 60.82] at twice that strength, a paired increase of 16.58 points [10.41, 21.29]; the rotated double-strength control recovered $-0.49\%$ [$-4.95$, $+3.52$]. Adding the fitted \emph{Here} and \emph{Let} output rows (Appendix~\ref{app:history}) raised recovery at the opening token from 32.15\% to 93.99\%, while recovery at the next six positions moved only from 52.36\% to 52.73\%. The opening-word change and the distributed change later in generation are therefore separable at fixed prefixes. Whether any of these programs shortens free-running generation, or preserves answers, was not measured; that requires new sampled answers.

\section{Details of the sparse local response measurements}\label{app:local}
For each layer $\ell$, let $z_\ell$ be the parent model's post-SwiGLU activation averaged over a 24-token prefix window. Holding that input fixed isolates the local response $y_\ell=(W^C_{\ell,\mathrm{down}}-W^B_{\ell,\mathrm{down}})z_\ell$. This comparison removes changes in gate and up projections, earlier layers and the resulting token trajectory. We used 48 questions for selection and fitting, then evaluated on 48 disjoint questions spanning 24 matched pairs of working and answer-stable prefixes. We report $1-\sum\|y-\hat y\|^2/\sum\|y\|^2$. The denominator includes the mean response, so a constant can score highly.

\paragraph{Which original columns carry the response?} In each of the 32 layers we selected donor down-projection columns in batches by the fit-set reduction in squared error, copying their learned values without rescaling. Selecting 64 of 12,288 columns per layer recovered 25.2\% of held-out response energy [95\% paired interval 24.7, 25.7], compared with 0.9\% [0.8, 0.9] for random columns. Recovery rose to 51.1\% with 256 columns and 97.1\% with 2,048. These figures describe the tested selection rule. They do not provide a lower bound on the number of contributing columns.

\paragraph{Can another set of weights produce the same response?} In each of layers 16--31, we selected 16 parent features with stable nonzero means across fit questions. We fitted a linear combination of those features to stay near one and multiplied it by a learned residual-stream vector. We calibrated output gains before rounding the changed weights to BF16. The resulting intervention changed 968,921 weights (0.01082\% of the model). Despite its compact support, its Frobenius norm was 1.873 times that of the full donor update to all 16 late down projections.

\begin{figure}[tb]
\centering\includegraphics[width=.94\linewidth]{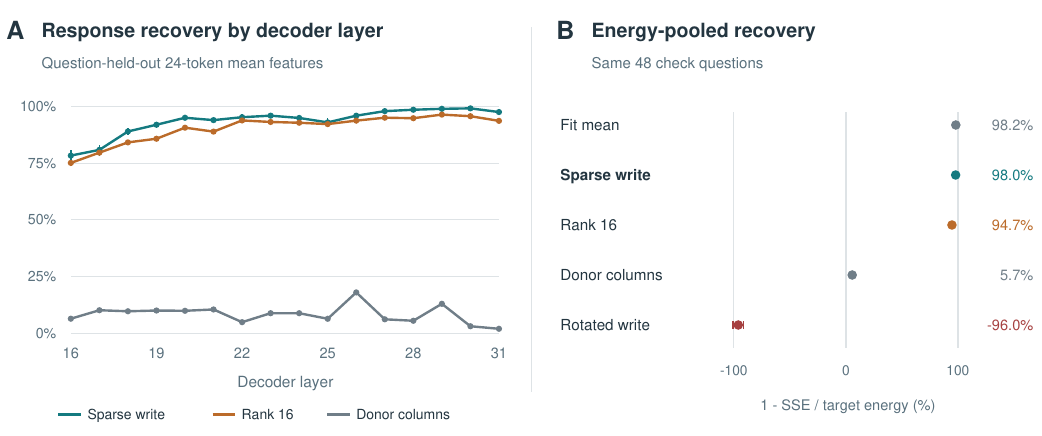}
\caption[Reconstruction of the local donor response]{\input{mechanism/sparse_write_caption}}\label{fig:sparse-write}
\end{figure}

On the 48 held-out questions the constructed write recovered 98.01\% of the local response [97.65, 98.36]. Copying the genuine donor changes on those same columns recovered 5.69\% [5.56, 5.82]. The genuine donor changes \emph{outside} those columns recovered 99.84\% on their own. A constant fit-set mean per layer recovered 98.17\%, evidence that much of the measured response is common across these window averages (Figure~\ref{fig:sparse-write}). On a further 60 disjoint questions, sampled in 20 matched triplets at a natural closing boundary, a working interior and an answer-stable interior, the constructed and genuine same-column updates recovered 97.34\% [96.58, 98.01] and 5.35\% [5.22, 5.47], respectively. The fit-set constant recovered 98.07\% there. This transfer concerns a layer-local response to fixed prefixes. A freely generating model changes its later inputs as soon as its computation diverges.

\paragraph{How far is the response shared across layers?} An uncentered singular-value decomposition of the 16 layer-wise fit means gave four shared directions that recovered 94.64\% of the pooled response on the 48 check questions [94.28, 94.98]. Giving each layer equal weight in scoring reduced recovery to 67.38\%. With a basis fitted to the normalized means of the other 15 layers, four directions recovered only 44.84\% of pooled energy, even using the target layer's own fit mean to set its coefficients. The centered output-head direction for the thinking-close token, scaled separately at each layer, recovered 0.061\%. These measurements identify structure in the mean shift and substantial layer specificity. They leave open which single-token or between-question variations drive stopping.

The choice of stable features has a precedent in the observation that a few massive activations, nearly constant across inputs, act as implicit bias terms \citep{massive24}. Here their linear combination supplies an approximately constant read. The update has the outer-product form used in rank-one model editing \citep{rome22}, with a target taken from a trained model's local response. The 0.8B experiment of \citet{takehi26} evaluated its edit through generation. Our local test measures the numerical effect of editing particular addresses at observed prefixes. Section~\ref{sec:independent} evaluates a separate sparse edit through generation on 256 questions.

\section{Sparse-edit construction and compression}\label{app:construction}
\paragraph{Direct edits after localization.}
The donor-informed edit selects 768 of 12,288 hidden MLP units in each of layers 16--31. For each neuron, we sum its share of the squared trained-minus-parent weight change in the gate, up, and down projection matrices. A selected unit receives its corresponding donor rows in the gate and up projections and its donor column in the down projection. This selects 150,994,944 parameter positions, 1.69\% of the 8,953,803,264 counted text-model parameter positions, and contains 11.46\% of the squared training update to the late MLPs. In BF16, 69,819,501 positions change value. A control uses the same mask and assigns one random sign to the three update factors of each selected neuron, balanced within each layer. After rounding, its update has 0.99929 times the target Frobenius norm.

The activation-informed edit adapts the sparse directional rule from the Qwen3.5-0.8B math experiment \citep{takehi26,takehiLogs}. From the unedited 9B model we collect residual outputs and gated MLP activations on four paired working and late-checking reasoning prefixes. For a given layer, let $u$ be the normalized mean late-minus-working residual, and let $a_j$ be the corresponding mean contrast in activation of neuron $j$. We rank down-projection columns $W_j$ by $(u^\top W_j)a_j$. We select 64 positive-scoring columns per layer and rank layers by leave-one-question-out contrasts computed without that question's contribution to the mask or direction. The two selected layers are edited as
\[
W'_j = W_j - 6 u (u^\top W_j).
\]
The operation reverses and amplifies the column component along $u$ before BF16 rounding. A control uses the same support and an orthogonal random direction with its strength calibrated separately in each layer to match the realized update norm. This rule uses forward activations of the base model and derives its eligible layers from the donor transplant experiments. Trace position and reasoning content covary in these discovery prefixes.

\paragraph{Compressing the learned update.}
Following task-vector arithmetic and layerwise singular-vector compression \citep{ilharco23,gargiulo25}, we factorized each of the 48 late-MLP update matrices with a rank-16 approximation and stored its factors in BF16, 20,238,520 compressed bytes in all. Independent row and column sign flips yield a control with the same pre-rounding singular spectrum and absolute coordinate magnitudes. Rank 16 held 19.88\% of the update's squared norm before rounding. After adding each factorized update to the BF16 parent, the realized rank-16 change explained 16.27\% of the trained update's squared norm (cosine 0.404), and the sign-rotated control explained $-15.31\%$ (cosine 0.0001). On the local down-projection response of Appendix~\ref{app:local}, rank 16 recovered 94.73\% [94.66, 94.79] (Figure~\ref{fig:sparse-write}). We did not generate with the rank-16 model, so how much behavioral transfer survives this compression is untested. Extending the factorization to all 96 MLP update matrices gives the same picture of a broad change: ranks 16, 64 and 256 retain 16.1\%, 22.4\% and 34.5\% of the squared weight change before rounding, and after merging into the BF16 parent the realized changes explain 12.4\%, 18.2\% and 30.7\% of it. The update is far from low-rank. The generation behavior of these factorized edits is also untested.

For exact reproduction, we also encoded the full late-MLP transplant relative to the public base. FM-Delta previously applied integer differencing and range coding to the lossless storage of fine-tuned checkpoints \citep{ning24}. We order the BF16 bit patterns and encode their differences with a probability table conditioned on base-weight magnitude using asymmetric numeral systems \citep{duda13}. Of 2,415,919,104 addressed entries, 923,758,022 changed bit pattern (38.24\%). The compressed numerical payload is 507,823,981 bytes (484.3 MiB), or 1.68 bits per addressed entry, compared with 4,831,838,208 bytes for the original BF16 matrices. Compressing the donor's matrices directly with Zstandard \citep{collet21zstd} needed 12.47 bits per entry, and the best simple per-matrix difference coding 2.59. The complete distribution package occupies 531,445,760 bytes, including tokenization and configuration files, decoder code, indices and archive padding. Reconstructing from the exact public parent reproduced all 427 deployed weight shards byte for byte. The decoder rebuilt 48 and copied 379 from the parent. The package is 9.09 times smaller than the raw selected BF16 matrices. This is a distribution saving. After reconstruction, generation uses the ordinary full-size model.

We then encoded the complete 96-matrix transplant that recovers 83.31\% of the donor's saving. It changes 1,821,745,284 of 4,831,838,208 addressed BF16 entries. Its residual data occupy 996,535,033 bytes, and the complete archive 1,020,825,600 bytes including the decoder and serving metadata, or 1.69 bits per addressed entry given the exact public parent. Two independent decoders processed all 1,152 frames and reproduced all 427 target tensors, so the reconstructed checkpoint is the one whose generations Section~\ref{sec:transfer} reports. For comparison, storing the rank-16, rank-64 and rank-256 singular factors of all 96 updates in FP32 required 101.0, 403.0 and 1,611.0 decimal MB as complete distribution archives. Compressing every package with the same Zstandard level-3 encoder gave 93.7, 373.1 and 1,491.6 MB for the factor packages and 1,002.6 MB for the exact edit, so the exact package was 32.8\% smaller than the compressed rank-256 package, which retains only 34.5\% of the squared update. These figures concern these particular representations; quantizing the factors would change both their size and the resulting checkpoint.

\section{Most of the shortening arose in the first training round and persists within matched openings}\label{app:history}
\paragraph{When did the shortening emerge?}
The original archive retained native generations after the first training round. We matched them to the parent and second-round runs on the same 498 development questions. Each checkpoint produced one sample per question at a 65,536-token ceiling. Reapplying the original scorer gave 434, 430 and 426 correct final answers, respectively. Mean generated length fell from 16,196 to 11,956 to 9,991 tokens. The first round saved 4,240 tokens per question [3,517, 4,996], or 68.3\% [60.1, 76.4] of the total reduction. The second round saved a further 1,965 [1,399, 2,535]. Reading the same runs at the 32K ceiling gave a first-round share of 70.1\% [63.1, 77.1]. Intervals resample questions within benchmark. Both rounds shared the parent run's prompt set, seed and generation budgets. The parent's runner used its language-model-only option to load the public multimodal checkpoint, while the two trained checkpoints used the text-model loader.

Across all 96 MLP matrices, the second-round weight displacement was 1.023 times the Euclidean norm of the first. Their cosine was 0.095, calculated from the original three-checkpoint tensor audit. Thus two updates of similar size accompanied different reductions in generated length. Testing which first-round coordinates carried its saving in a fresh transplant would require recovering the first-round weights.

\paragraph{Does a different opening account for the trained model's brevity?}
We returned to the original 64K-budget development traces: eight draws for each checkpoint on 198 GPQA-Diamond \citep{rein24gpqa}, 150 MATH \citep{hendrycks21} and 150 MMLU \citep{hendrycks21mmlu} questions, or 7,968 traces altogether. The trained model began 2,027 of 3,984 draws with the word \emph{Here}, compared with 1,050 for the parent. Across all draws, the trained model averaged 9,787 generated tokens and the parent 15,959 (ratio 0.613 [0.599, 0.629]). The original 0.66 ratio came from the separate 32K held-out evaluation.

Pairing by question, seed and sample index left 2,928 pairs with the same first word. Among them, Concise still generated 5,443 fewer tokens on average [4,950, 5,945]. To check longer openings, we removed the collector's fixed wrapper and re-tokenized the decoded response. The reference tokenizer and two alternative configurations agreed on all 3,984 pairwise common-prefix lengths up to 128 tokens. The native generation IDs were unavailable. Complete re-tokenized lengths equaled recorded generation counts in 6,281 of the 7,968 traces.

Among 721 draw pairs sharing at least the first 32 response tokens, Concise used 4,756 fewer generated tokens [4,108, 5,453]. These pairs spanned 347 questions and included 230 GPQA-Diamond, 250 MATH and 241 MMLU draws. At 64 matching tokens the difference was 4,444 [3,163, 5,933] over 116 pairs on 90 questions (42, 55 and 19 draws from the same sources). Intervals resample whole questions within source, keeping all draws together. Selecting pairs by what both models actually wrote is a post-sampling condition. The observed gap within matching openings does not estimate what would happen if a decoder forced the same opening.

\paragraph{Opening words in the self-training targets.} We reconstructed all 8,920 selected training traces from the two rounds, matching prompt and target IDs to the stored sequence in every case. Across independent candidate draws in the two rounds, 2,475 of 2,602 traces beginning with \emph{Let} or its recorded variants required a forced answer. Among naturally correct candidates for the same question, choosing the shortest rather than drawing uniformly increased the share starting with \emph{Here} by 1.96 points [1.28, 2.65] in round one and 0.95 points [0.34, 1.56] in round two. These estimates describe the historical selection procedure. They leave open how individual words affect a subsequently trained model.

We also fitted a direct edit to the two output-head rows for \emph{Here} and \emph{Let}, changing 8,100 stored BF16 entries in the parent. On 48 development questions held out from coefficient fitting it removed 96.97\% [94.73, 98.69] of the donor-to-parent divergence at the first generated token. A rotated edit at the same addresses removed 4.14\%. At the following six measured positions the targeted edit removed only 0.18\%. This local prediction test supplies a control for opening-word preference. Free-running length after the edit was unmeasured.

\section{Verbatim loops are rare in the parent's traces}\label{app:verbatim}
\paragraph{Which inefficiency is available to edit?} A census of historical Qwen3.5-9B parent traces scored verbatim loops by the share of word 8-grams repeated in the last 3,000 thinking words. Using a threshold of 0.5, only two of 350 truncated traces among 3,622 historical 32K generations qualified. None of 2,116 long, naturally finished traces qualified. This check misses paraphrased or semantic repetition. It grounds the distinction between unused deliberation in this parent and the severe verbatim cycling that motivated the smaller-model edit. The source-hashed census is included with the paper.

\section{Supplementary detail for the main text}\label{app:supp}
\paragraph{ShorterBetter, next-token comparison.} Before free generation, we compared next-token predictions. On 128 mathematics questions the forward transplant reproduced 78.9\% [75.3, 82.4] of the donor's change in next-token predictions after generation had started, and the reverse transplant reversed 67.4\% of it; on 256 fresh questions the forward share replicated at 76.4\% [75.0, 77.7]. On the 256 fresh questions the opening token behaves as a switch: the parent preferred \emph{Okay} and ShorterBetter preferred \emph{First} on every question, and swapping the MLPs in either direction swapped every preference. On the 128 mathematics questions ShorterBetter opened with \emph{First} on 87 and the forward swap on 61. In Concise-9B, the transplant removes 90.80\% of the donor-to-parent next-token divergence deep in reasoning traces (Appendix~\ref{sec:kl}).

\paragraph{ShorterBetter, delivery and the reverse hybrid.} Unlike the Qwen transplant, which delivered more correct answers than its parent by 8,192 tokens (112 against 63), the ShorterBetter forward swap delivered fewer even by then (48 against 58): in this lineage brevity costs answers rather than delivering them sooner. The reverse hybrid, ShorterBetter with the parent's MLPs, is useful in its own right. It used 27.4\% [20.1, 34.3] fewer tokens than the parent on the 128 problems and 17.1\% [14.6, 19.7] on the 256 newly written ones at 8,192 tokens, with 68 against 65 and 57 against 51 correct answers ($+2.34$ points on each, [$-4.69$, $+9.38$] and [$-3.52$, $+8.20$]); both accuracy intervals still allow losses larger than two points. Against the donor it gained 25.0 points [15.6, 34.4].

\paragraph{Identical histories, details.} After a correct forced answer, remaining thinking fell from 7,924 to 5,040 tokens and naturally delivered correct answers rose from 158 to 179 of 192, with 189 correct for both models after forced answers. After a wrong one, remaining thinking fell from 12,410 to 9,978 tokens; the relative saving was smaller than after a correct answer by 16.8 points [9.1, 23.9]. The transplant lost two of the parent's 30 repairs and never repaired an answer that the parent had finished wrong. Repairs remained long: 55 of the transplant's 56 came after at least 4,096 further thinking tokens.

\paragraph{Competition mathematics, details.} On the 64-problem panel the parent delivered 34 correct answers by 32,768 tokens and 51 by 65,536. Subtracting the update made the model think longer on 52 problems and shorter on 7; the other 5 reached the ceiling in both models. It gained 3 answers and lost 11, and on every loss it spent more tokens than the parent. On the 128-problem panel it thought longer on 100 problems; by 32,768 tokens it had delivered 38 correct answers against the parent's 71, and by 65,536 tokens it had gained 7 and lost 19. In the same runs, by 32,768 tokens the full edit had delivered 46 correct answers against the parent's 34 ($+18.8$ points [7.8, 29.7]), and 50 against 48 counting forced answers at that point. At 65,536 tokens five questions improved and five regressed (paired native-accuracy interval $-9.38$ to $+9.38$ points); including forced answers the parent scored 53 of 64 and the edit 51, a panel too small to establish the two-point margin.

\paragraph{Placement at the first token.} A first control took nine whole trained MLP layers from each half, matched to the late half's squared update. It reproduced Concise-9B's first predicted token less closely than the late half did on all 256 questions, by 0.140 nats [0.122, 0.158]. Against the finer control that also matches the number of changed weights the advantage was only 0.031 [0.023, 0.039], and across the next six positions it reversed, the count-matched control being closer to Concise-9B by 0.012 nats [0.010, 0.013]; at the first token, most of the apparent placement effect follows how many weights changed.

\paragraph{The Llama pair.} On the 128 problems the CRISP MLP swap used 4.6\% fewer tokens than the parent [$-1.9$, $+10.8$]; final correct answers were 84, 78 and 83 for parent, donor and swap. Twenty-two of the 128 problems appear in the donor's published training prompts; on the other 106 the donor used 10.4\% more tokens than its parent [2.0, 20.1].

\end{document}